\documentclass[journal]{IEEEtran}
\usepackage[T1]{fontenc}
\usepackage{cite}
\usepackage{amsmath,amsfonts}
\usepackage{algorithmic}
\usepackage{algorithm}
\usepackage{array}
\usepackage[caption=false,font=normalsize,labelfont=sf,textfont=sf]{subfig}
\usepackage{textcomp}
\usepackage{stfloats}
\usepackage{balance}
\usepackage{etoolbox}
\usepackage{url}
\usepackage{verbatim}
\usepackage{graphicx}
\usepackage{placeins}
\usepackage{amsthm}
\usepackage{xcolor}
\usepackage{hyperref}

\theoremstyle{plain}
\newtheorem{theorem}{\textbf{\textit{Theorem}}}
\newtheorem{definition}{\textbf{\textit{Definition}}}

\definecolor{responseblue}{RGB}{0,0,255}

\makeatletter
\def\th@plain{%
  \thm@notefont{}%
  \itshape
  \def\@begintheorem##1##2{%
    \item[\hskip\labelsep \theorem@headerfont ##1\ ##2.]}%
  \def\@opargbegintheorem##1##2##3{%
    \item[\hskip\labelsep \theorem@headerfont ##1\ ##2\ (##3).]}%
}
\def\theorem@headerfont{\normalfont\bfseries}
\makeatother

\makeatletter
\let\diga@original@addtodblcol\@addtodblcol
\def\@addtodblcol{%
  \begingroup
  \@setfloattypecounts
  \@bitor\@currtype\@dbltoplist
  \if@test
    \endgroup
    \@cons\@deferlist\@currbox
  \else
    \endgroup
    \diga@original@addtodblcol
  \fi
}
\makeatother

\makeatletter
\patchcmd{\@BAlancecol}{\unvbox1\vfil}{\unvbox1}{}{}
\patchcmd{\@BAlancecol}{\vfil}{}{}{}
\makeatother

\begin{document}
\flushbottom
\setlength{\parskip}{0pt plus 0.2pt}

\title{DiGAConv: Diffusion-driven Guidance-modulated Adaptive Convolution for Pansharpening}

\author{Chenghao Yue$^{\dagger}$, Ran Ran$^{\dagger}$, Yu Zhong, Zihan Cao, Hong-Xia Dou*, Liang-Jian Deng, \textit{Senior Member, IEEE}

  \thanks{Chenghao Yue, Ran Ran, Yu Zhong, Zihan Cao, and Liang-Jian Deng are with the University of Electronic Science and Technology of China, Chengdu 611731, China. Chenghao Yue and Ran Ran are the equal contribution.}

  \thanks{Hong-Xia Dou is with the School of Sciences, Xihua University, Chengdu 610039, China.}

  \thanks{\mbox{Corresponding author: Hong-Xia Dou, e-mail: hongxiadou1991@126.com.}}}
    
\markboth{IEEE Transactions on Computational Imaging}%
{Yue \MakeLowercase{\textit{et al.}}: DiGAConv for Pansharpening}

\maketitle

\begin{abstract}
Standard convolutional kernels in pansharpening often face challenges due to spatial invariance, resulting in limited adaptability and efficiency in feature extraction. To tackle these issues, we introduce an innovative approach called Diffusion-driven Guidance-modulated Adaptive Convolution (DiGAConv), which utilizes structural guidance to modulate convolutional kernels. In our method, guidance is extracted from ground truth (GT) images during the training phase, while during inference, a diffusion model generates similar guidance conditioned solely on the available inputs. Our approach is supported by Singular Value Decomposition (SVD) analysis, demonstrating that broadcast guidance can increase thresholded numerical rank under sufficient scaling conditions, addressing insufficient feature extraction in heterogeneous fusion tasks. We have designed a comprehensive three-stage training strategy to ensure robust guidance generation and present DGNet, a highly efficient network constructed using DiGAConv. Extensive experimental evaluations on WorldView-3, GaoFen-2, and QuickBird datasets reveal consistently competitive performance in both reduced and full-resolution scenarios. Additionally, the extension of our method to the hyperspectral image super-resolution on CAVE and HARVARD datasets further confirms the generalization capabilities of our approach. To the best of our knowledge, this represents the first work to incorporate GT-derived guidance into adaptive convolutions specifically for pansharpening. Code will be available at https://github.com/detimage123/DiGAConv.
\end{abstract}


\section{Introduction}

\begin{figure}[h]
    \centering
    \includegraphics[width=1\linewidth]{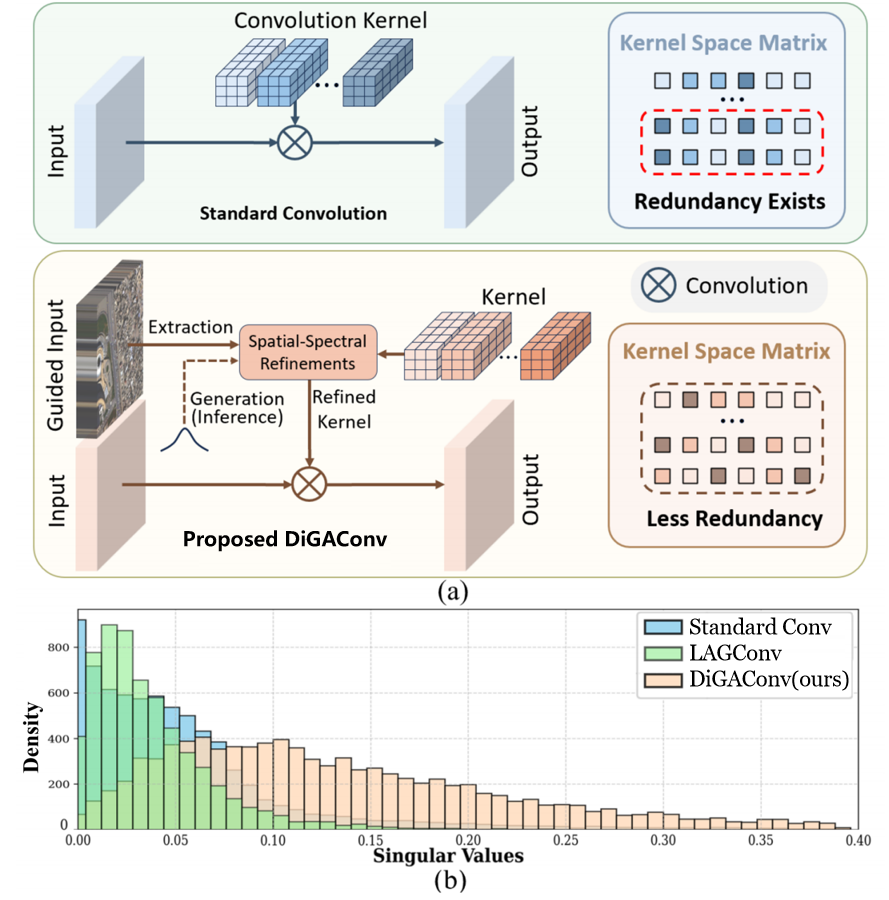} 
    \caption{(a) A comparison of the principles between standard convolution and the proposed DiGAConv. (b) A comparison of singular value distributions for three different types of convolution kernels after channel unfolding, showing fewer near-zero singular values for the illustrated DiGAConv kernels compared to standard and existing adaptive convolutions. This is an empirical comparison at the plotted scale.}  
    \label{mot}
\end{figure}

High-resolution multispectral (HRMS) images are crucial for capturing detailed geographic information, yet satellite sensor constraints, such as payload and bandwidth restrictions, often limit their direct acquisition. Pansharpening addresses this challenge by fusing high-resolution panchromatic (PAN) images with low-resolution multispectral (LRMS) images to produce HRMS images, enhancing spatial resolution while preserving spectral fidelity, which is vital for applications like environmental monitoring, agricultural assessment, and urban planning. Pansharpening techniques are broadly categorized into traditional methods---including component substitution (CS) \cite{CS}, multiresolution analysis (MRA) \cite{MRA}, and variational optimization (VO) \cite{VO}---and deep learning (DL) methods, particularly convolutional neural networks (CNNs), which have shown significant advancements \mbox{in recent years \cite{CNN}.}

Standard convolutional kernels can exhibit concentrated singular-value spectra, as illustrated in Fig. \ref{mot}(b). While a low-rank structure can provide implicit regularization, in pansharpening requiring the integration of heterogeneous information (spatial from PAN, spectral from LRMS), kernels may lack representational capacity to capture complex spatial-spectral interactions. Adaptive convolution can learn kernel configurations during training \cite{adaptiveconv}. In this work, we investigate whether structural guidance from the target domain can improve kernel representations for pansharpening. Compared with input features, GT images have rich spatial-spectral information. Hence, incorporating structural guidance signals (extracted from GT during training, generated via diffusion at inference) to modulate kernels leverages their structural information, effectively enhancing representational capacity and improving performance. The underlying motivation is that some learned kernels have many near-zero singular values. Structural guidance can reshape their spectra and enable different feature transformations. Fig. \ref{mot} illustrates this motivation through singular value decomposition (SVD) analysis; Theorem \ref{thm:rank_enhancement} gives sufficient conditions for an increase \mbox{in thresholded numerical rank.}

Generating high-quality guidance for HRMS images is challenging due to fusion complexity. Diffusion models (DMs) have achieved breakthroughs in image generation through iterative denoising, rendering them ideal for generating guidance. We propose Diffusion-driven Guidance-modulated Adaptive Convolution (DiGAConv), which modulates kernels efficiently with DM-generated guidance. Combined with DiGAConv, we design DGNet for pansharpening. To enhance guidance generation, we adopt a novel three-stage training strategy enabling the DM to better learn and \mbox{fit guidance in pretraining.}

The contributions of this work are as follows:
\begin{itemize}
\item This work presents an SVD-based analysis of guidance-modulated kernels. We establish sufficient conditions under which broadcast guidance increases average singular value and can increase thresholded numerical rank, complemented by empirical comparisons \mbox{of learned kernel spectra.}
\end{itemize}
\begin{itemize}
\item A novel approach to addressing redundancy in standard convolutional kernels is introduced through the strategic utilization of GT-derived guidance for optimization. This work proposes DiGAConv, an adaptive convolution framework that leverages DMs to generate high-quality GT-derived guidance. This constitutes the first successful integration of GT-derived guidance into adaptive \mbox{convolutions for pansharpening applications.}
\end{itemize}
\begin{itemize}
\item DGNet, an efficient network architecture built upon DiGAConv, is introduced with an innovative three-stage training strategy. This systematic methodology is specifically engineered to optimize the diffusion model's learning process during pretraining, significantly enhancing its capacity to \mbox{generate robust high-quality guidance.}
\end{itemize}
\begin{itemize}
\item Extensive experimental evaluations across multiple standard benchmark datasets demonstrate that the proposed methodology achieves superior performance compared to recent state-of-the-art pansharpening techniques, establishing new competitive \mbox{benchmarks in the field.}
\end{itemize}

\section{Related Works}
\subsection{DL-based Methods for Pansharpening}
Deep learning (DL)-based methods have transformed image fusion by leveraging hierarchical feature learning and complex relationship modeling \cite{vivone2024deep}. In pansharpening, PNN \cite{Masi_Cozzolino_Verdoliva_Scarpa_2016} introduced a lightweight three-layer convolutional network, setting a benchmark for spatial-spectral fidelity. PanNet \cite{Yang_Fu_Huang_Huang_2017} improved performance by incorporating high-frequency information explicitly, while DRPNN \cite{wei2017drpnn} utilized residual learning to facilitate \mbox{training of deeper networks.}

Recent image fusion research includes guided nonlocal patch regularization with efficient filtering-based inversion for multiband fusion \cite{unni2022guided}, cross-scale interaction with spatial-spectral enhanced window attention for pansharpening \cite{lu2024crossscale}, and multi-task semi-supervised image fusion \cite{wang2024general}. Other approaches include Pan-Mamba \cite{he2024pan}, which uses state space modeling for pansharpening, deep hyperspectral image fusion with iterative spatio-spectral regularization \cite{DHIF}, and zero-shot semi-supervised pansharpening \cite{cao2024zero}. These methods address complementary aspects of spatial-spectral fusion. Our work focuses on using structural guidance \mbox{to modulate convolutional kernels.}

\subsection{Diffusion-based Models}

DMs \cite{Ho_Jain_Abbeel_2020,DDFSRM,diffir} have attracted considerable attention for modeling complex data distributions through iterative denoising, with applications in image synthesis, super-resolution, and image restoration. The core principle of DMs lies in their ability to gradually refine data by reversing a diffusion process, which systematically adds noise and then learns to \mbox{recover the original distribution.}

Theoretically, Denoising Diffusion Probabilistic Models (DDPMs) \cite{Ho_Jain_Abbeel_2020} define a lengthy parameterized Markov chain that iteratively transforms an image \(x_0\) into Gaussian noise via a forward process and learns to reverse it. The forward process adds Gaussian noise over \(T\) discrete timesteps:
\begin{equation}
q(x_t|x_{t-1}) = \mathcal{N}(x_t; \sqrt{1-\beta_t}x_{t-1}, \beta_t\mathbf{I}),
\end{equation}
where \(\{\beta_t\}_{t=1}^T\) represents a predefined noise schedule. Due to the Gaussian nature, sampling from any timestep follows:
\begin{equation} 
q(x_t|x_0) = \mathcal{N}(x_t; \sqrt{\bar{\alpha}_t}x_0, (1-\bar{\alpha}_t)\mathbf{I}), 
\label{eq:1}
\end{equation}
where \(\bar{\alpha}_t = \prod_{i=1}^t(1-\beta_i)\) and \(\alpha_t = 1-\beta_t\). For efficient training, DDPM utilizes a reparameterization trick:
\begin{equation}
x_t = \sqrt{\bar{\alpha}_t}x_0 + \sqrt{1-\bar{\alpha}_t}\epsilon, \quad \epsilon \sim \mathcal{N}(0, \mathbf{I}).
\label{eq:2}
\end{equation}
The reverse process is parameterized as \(p_\theta(x_{t-1}|x_t) = \mathcal{N}(x_{t-1}; \mu_\theta(x_t,t), \Sigma_\theta(x_t,t))\), where \(\theta\) denotes learnable parameters. Rather than directly predicting \(\mu_\theta(x_t,t)\), the model predicts noise \(\epsilon\), allowing the mean to be expressed as:
\begin{equation}
\mu_\theta(x_t, t) = \frac{1}{\sqrt{\alpha_t}}\left(x_t - \frac{\beta_t}{\sqrt{1-\bar{\alpha}_t}}\epsilon_\theta(x_t, t)\right).
\end{equation}
The training objective simplifies to:
\begin{equation} 
\mathcal{L}_{simple} = \mathbb{E}_{x_0,\epsilon,t}\left[\|\epsilon - \epsilon_\theta(x_t,t)\|^2\right].
\end{equation}

Notable variants include latent diffusion models \cite{Rombach_2022_CVPR} and score-based generative models \cite{Song_Ermon_2019}. In pansharpening, recent works have explored DMs for direct HRMS generation. PanDiff \cite{Meng_Shi_Li_Zhang_2023} formulates pansharpening as a conditional denoising diffusion process. DDIF \cite{cao2024ddif} introduces coarse-grained style modulation and fine-grained wavelet modulation to integrate complementary information from different modalities. HFreqdiff, introduced in progressive alignment degradation learning \cite{zhao2025hfreqdiff}, incorporates high-frequency details into a diffusion framework with frequency-selective extraction. ResPanDiff \cite{cao2025respandiff} models residual inference and reports fusion with 15 sampling steps. Although these approaches reduce the cost of diffusion-based fusion, their generation process does not explicitly modulate convolutional kernels. Our approach instead uses a compact diffusion process to generate guidance for adaptive convolutions, with a kernel-rank \mbox{analysis given in Theorem \ref{thm:rank_enhancement}.}

\subsection{Adaptive Convolution Techniques}
The spatial invariance of standard convolution limits its adaptability to varying input content, driving the development of adaptive convolution techniques in computer vision tasks \cite{Chen_Dai_Liu_Chen_Yuan_Liu_2020}. This limitation becomes particularly pronounced when dealing with heterogeneous scenes where different regions require distinct processing strategies. Traditional convolution applies the same kernel weights across all spatial locations, potentially leading to suboptimal feature extraction in areas with varying characteristics. This uniform treatment results in computational inefficiency and inadequate capture of local features. Input-adaptive convolution adjusts kernel parameters according to the input, whereas spatially adaptive methods additionally vary \mbox{processing across image regions.}

In pansharpening, adaptive convolution has been investigated to improve feature extraction from heterogeneous scenes. SpanConv \cite{SpanConv} constructs convolutional kernels by spanning a learned kernel space, reducing parameters while retaining competitive fusion performance. CANConv \cite{duan2024} combines content-adaptive convolution with non-local self-similarity through similarity-based region partitioning and partition-wise adaptive convolution. LAGConv \cite{Jin_Zhang_Jiang_Vivone_Deng_2022} generates local-context adaptive kernels with a global harmonic bias. These approaches illustrate different ways to adapt convolutional processing to spatial-spectral content and motivate the use of structural \mbox{guidance in our method.}

\begin{figure*}[!t]
    \centering
    \renewcommand{\floatpagefraction}{0.8} 
    \includegraphics[width=1\linewidth]{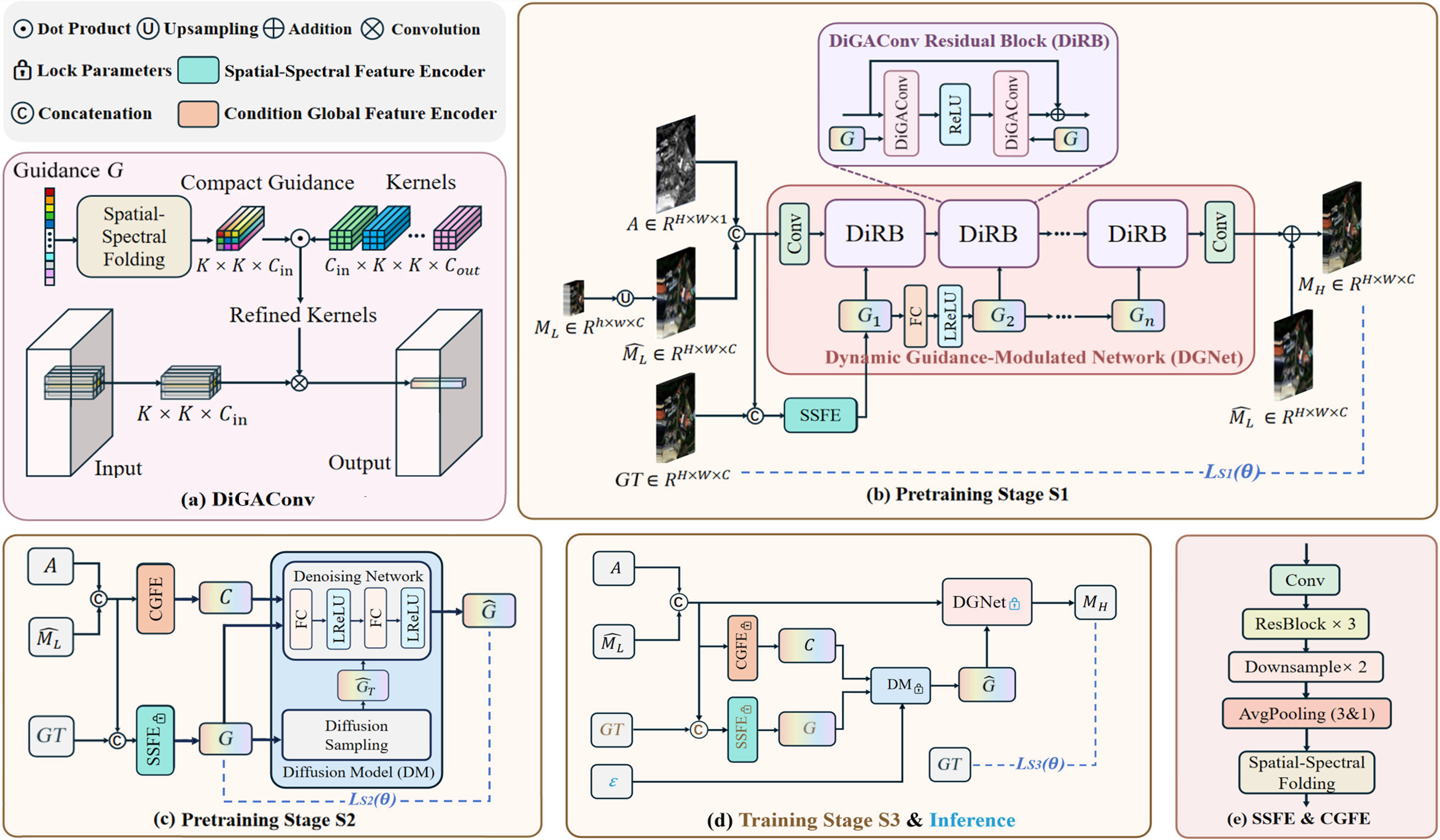} 
    \caption{Overall architecture of the proposed network. Loss computation targets across the three training stages are indicated by dashed connections. (a) The DiGAConv structure: GT-derived guidance $\mathbf{G}$ modulates standard kernels $\mathbf{K}_s$ via element-wise multiplication to generate adaptive kernels $\mathbf{W}$. (b) Stage S1: SSFE extracts $\mathbf{G}_{\text{GT}}$ from concatenated GT, LRMS, and PAN image to guide DGNet. Joint optimization establishes the optimal guidance space for fusion. (c) Stage S2: With frozen SSFE weights, DM learns to generate guidance conditioned on vector $\mathbf{C}$ from CGFE, fitting the distribution of $\mathbf{G}_{\text{GT}}$. (d) Stage S3 and Inference: In S3, frozen CGFE/SSFE/DM modules enable DGNet optimization with DM-generated guidance to bridge the distribution gap. During inference, Gaussian noise initializes DM denoising to synthesize guidance conditioned on available inputs for DGNet fusion. (e) Encoders: SSFE uses $3 \times 3$ pooling for spatial-spectral guidance extraction; CGFE uses $1 \times 1$ pooling for spectral conditioning, avoiding spatial interference with DM.}
    \label{fig:overview}
\end{figure*}

\section{Method}
In this section, we use multiple symbols to represent different images. The PAN image is denoted as \( A \in \mathbb{R}^{H \times W \times 1} \), where \( H \) and \( W \) are the height and width. The LRMS image is denoted as \( M_{L} \in \mathbb{R}^{h \times w \times C} \), in which \( h = {\frac{H}{4}} \), \( w = {\frac{W}{4}} \) and \( C \) represents its channel count. \( \hat{M}_{L} \in \mathbb{R}^{H \times W \times C} \), \( M_{H} \in \mathbb{R}^{H \times W \times C} \) indicates the upsampled LRMS image and the target HRMS image, respectively. The GT image is represented by \(M_H\); \(G\) \mbox{denotes the extracted guidance.}

\subsection{Mathematical Formulation}

\begin{definition}[Thresholded Numerical Rank]
\label{def:effective_rank}
For a matrix $\mathbf{W} \in \mathbb{R}^{m \times n}$ ($m \geq n$) with singular values $\sigma_1(\mathbf{W}) \geq \cdots \geq \sigma_n(\mathbf{W})$ and threshold $\epsilon > 0$:
\begin{equation}
\mathrm{rank}_\epsilon(\mathbf{W}) := |\{i : \sigma_i(\mathbf{W}) \geq \epsilon\}|.
\end{equation}
\end{definition}

\begin{definition}[Average Singular Value]
\label{def:avg_singular}
\mbox{For a matrix $\mathbf{W} \in \mathbb{R}^{m \times n}$:}
\begin{equation}
\bar{\sigma}(\mathbf{W}) := \frac{1}{n}\sum_{i=1}^{n}\sigma_i(\mathbf{W}).
\end{equation}
\end{definition}

\begin{theorem}[Numerical Rank under Broadcast Guidance]
\label{thm:rank_enhancement}
Let $\mathbf{W}\in\mathbb{R}^{m\times n}$ ($m\geq n$) be a nonzero unfolded kernel. Let $\mathbf{g}\in\mathbb{R}^m$ be guidance broadcast across its columns, and define $\mathbf{G}=\mathrm{diag}(\mathbf{g})$. For a threshold $\epsilon>0$, assume:
\begin{enumerate}
    \item[(i)] $\mathrm{rank}_\epsilon(\mathbf{W})=k<n$.
    \item[(ii)] $\min_j|g_j|\geq\alpha>1$.
\end{enumerate}
Then the modulated kernel
\begin{equation}
\mathbf{W}'=(\mathbf{g}\mathbf{1}_n^\top)\odot\mathbf{W}
=\mathbf{G}\mathbf{W}
\label{eq:broadcast_equivalence}
\end{equation}
satisfies $\sigma_i(\mathbf{W}')\geq\alpha\sigma_i(\mathbf{W})$ for every $i\leq n$. Consequently,
\begin{equation}
\bar{\sigma}(\mathbf{W}')\geq\alpha\bar{\sigma}(\mathbf{W})
>\bar{\sigma}(\mathbf{W}),
\end{equation}
and
\begin{equation}
\mathrm{rank}_\epsilon(\mathbf{W}')\geq
\mathrm{rank}_{\epsilon/\alpha}(\mathbf{W})\geq k.
\end{equation}
The numerical-rank increase is strict if at least one $i>k$ satisfies $\sigma_i(\mathbf{W})\geq\epsilon/\alpha$. \mbox{Algebraic rank is preserved.}
\end{theorem}

\noindent\textit{Proof.} Broadcasting gives $(\mathbf{G}\mathbf{W})_{ij}=g_iW_{ij}$, proving Eq. \eqref{eq:broadcast_equivalence}. Assumption (ii) implies $\mathbf{G}^\top\mathbf{G}\succeq\alpha^2\mathbf{I}$, where $\succeq$ denotes positive-semidefinite order. Therefore,
\begin{equation}
\mathbf{W}'^{\!\top}\mathbf{W}'
=\mathbf{W}^\top\mathbf{G}^\top\mathbf{G}\mathbf{W}
\succeq\alpha^2\mathbf{W}^\top\mathbf{W}.
\end{equation}
The variational characterization of eigenvalues yields $\sigma_i^2(\mathbf{W}')\geq\alpha^2\sigma_i^2(\mathbf{W})$. Taking square roots and summing proves the average bound, which is strict because $\alpha>1$ and $\mathbf{W}\ne0$. Every singular value of $\mathbf{W}$ above $\epsilon/\alpha$ maps to one of $\mathbf{W}'$ above $\epsilon$, giving the numerical-rank bound and its strictness condition. Since $\mathbf{G}$ is invertible, \mbox{algebraic rank is unchanged.} \hfill\textit{Q.E.D.}

\noindent\textit{\textbf{Remark 1.}} The theorem concerns thresholded numerical rank, which depends on scale, rather than algebraic rank. Its scaling condition is sufficient and is not imposed by our network. General learned guidance can increase or decrease singular values, so the theorem does not guarantee enhancement for every sample. Our core insight remains that spatial-spectral guidance can improve fusion; the learned spectra in Fig. \ref{mot}(b) and the fusion experiments are empirical evidence. Neither numerical-rank growth nor a larger average singular value alone guarantees better generalization \mbox{or lower computational cost.}

During training, we extract guidance from ground-truth images via encoder $f_{\text{SSFE}}$:
\begin{equation}
    \mathbf{G}_{\text{GT}} = f_{\text{SSFE}}(\text{Concat}(\mathbf{M}_H, \mathbf{\hat{M}}_{L}, \mathbf{A})).
\end{equation}

\noindent At inference, we learn \mbox{a conditional distribution via DM:}
\begin{equation}
    \mathbf{G} \sim p_\theta(\mathbf{G} | \mathbf{C}), \quad \mathbf{C} = f_{\text{CGFE}}(\mathbf{\hat{M}} _L, \mathbf{A}).
\end{equation}

\noindent This formulation trains the model to generate guidance of similar quality to $\mathbf{G}_{\text{GT}}$ conditioned only on available inputs. The three-stage training strategy ensures consistency between training \mbox{and inference guidance distributions.}

\subsection{Diffusion-driven\\Guidance-modulated Adaptive Convolution}
We present a novel DiGAConv approach that effectively employs GT-derived guidance generated by DM as guidance, as illustrated in Fig. \ref{fig:overview}(a). DiGAConv uses spatial-spectral guidance to adapt convolutional kernels whose learned singular-value spectra may contain many near-zero components. As shown in Fig. \ref{mot}(b), standard convolution kernels have a relatively high redundancy with many near-zero singular values after SVD. By incorporating GT-derived guidance with rich structural information, we aim to reduce spectral concentration and enhance \mbox{the model's representational capacity.}

Given an input feature \( F_{in} \in \mathbb{R}^{H \times W \times C_{in}} \), where \( C_{in} \) represents the number of input channels, we employ a sliding window mechanism to extract spatially local patches. For each spatial location \((i,j)\), a corresponding patch \( P_{i,j} \) of size \( K \times K \times C_{in} \) is defined, centered at that position:
\begin{equation}
P_{i,j} = \widetilde{F}_{in}[i:i+K,\,j:j+K,\,:],
\end{equation}
where \(\widetilde{F}_{in}\) is \(F_{in}\) padded by \((K-1)/2\) pixels on each side for odd \(K\), and \(0\leq i<H\), \(0\leq j<W\). The standard convolution kernels \( K_s \in\mathbb{R}^{C_{in} \times K \times K \times C_{out}}\) are dynamically adjusted by combining with the GT-derived guidance \( G \)  (as detailed in Sec.III-C and Sec.III-D). This adjustment is achieved through an element-wise multiplication operation:
\begin{equation}
W = \phi(G) \odot K_s,
\end{equation}
where \(\phi(\cdot)\) represents the spatial-spectral folding and \(\odot\) denotes the Hadamard product. The $K^2C_{in}$ guidance coefficients are broadcast over output channels: $W_{c,u,v,o}=g_{c,u,v}(K_s)_{c,u,v,o}$. Unfolding with $(c,u,v)$ as the row index and $o$ as the column index gives Eq. \eqref{eq:broadcast_equivalence}, connecting this Hadamard operation to Theorem \ref{thm:rank_enhancement}. The spatial-spectral folding operation transforms the guidance into a suitable format that matches the dimensionality of the convolution kernels, ensuring effective integration of the guidance's structural information. This formulation enables the kernel weights to effectively capture rich spatial and spectral information encoded in the guidance. The adaptive kernel that is generated is subsequently applied to the transformed patches, effectively producing the \mbox{final output feature map:}
\begin{equation}
F_{out}(i,j) =  W * P_{i,j} \in \mathbb{R}^{C_{out}},
\end{equation}
where \(*\) denotes the convolution operation. This approach uses GT-derived guidance to modulate the spatial-spectral coefficients of the convolution kernel. Theorem \ref{thm:rank_enhancement} shows that, under its scaling condition, broadcast modulation increases average singular value and does not decrease thresholded numerical rank; strict numerical-rank enhancement additionally requires a singular value to cross the specified threshold. These conditions are not enforced in training. The learned guidance and its effect on fusion quality are therefore evaluated through the \mbox{spectral comparisons and experiments.}

\subsection{Three-stage Training Strategy}
\noindent\textbf{(1) Stage S1: Pretraining for Guidance Extraction.} This stage consists of two components, including Spatial-Spectral Feature Encoder (SSFE) and the Dynamic Guidance-modulated Network (DGNet), which jointly optimize to indicate the direction for the guidance generation. The structure of SSFE is illustrated in Fig. \ref{fig:overview}(f). Specifically, GT, LRMS, and PAN images are concatenated as input \( X \in \mathbb{R}^{H \times W \times C_{\mathrm{in}}} \), where \( C_{\mathrm{in}} \) denotes the number of input channels. The channels are expanded to \( C_h \) through a convolution operation, with \( C_h \) representing the number of hidden channels. The expanded features undergo processing through three residual convolutional blocks, which collectively generate the initial guidance \( G^{'} \in \mathbb{R}^{K \times K \times 2C_{h}} \) through a series of downsampling operations, including PixelUnshuffle, boundary-unpadded downsampling convolution, and global max pooling. The final guidance \( G \) is obtained through \mbox{spatial-spectral unfolding, defined as:}
\begin{equation}
G = \sigma_l(W_lG^{'}_f) \in \mathbb{R}^{K^2C_h},
\end{equation}
where \( \sigma_l \) denotes the \(\mathrm{LeakyReLU} \) activation, \( W_l \in \mathbb{R}^{K^2C_h \times 2K^2C_h} \) represents the weights of the linear layer, and \( G^{'}_f \) is the flattened \mbox{one-dimensional representation of \( G^{'} \).}

In DGNet, the guidance \( G \) is utilized by DiGAConv to guide its adaptive convolution process, generating the fused HRMS image. As shown in Fig. \ref{fig:overview}(b), DGNet consists of three primary components: a feature fusion head, a dynamic residual network, and a fusion reconstruction tail.  The feature fusion head begins by taking the concatenated LRMS and PAN images as input and applies a channel expansion convolution to produce the initial feature $F \in \mathbb{R}^{ H \times W \times C_h }$. This feature is then processed through a dynamic residual network composed of n DiGAConv residual blocks (DiRBs). The feature transformation through the i-th DiRB is expressed as: 
\begin{equation} F_i = W_d^2(\sigma(W^1_d(F_{i-1})))+F_{i-1}, F_i \in \mathbb{R}^{H \times W \times C_h}, \end{equation} where \( W_d^1, W_d^2 \) indicates the DiGAConv. Between residual blocks, the guidance is dynamically transformed via a linear layer and a \( \mathrm{LeakyReLU} \) activation. Finally, the refined features, obtained through a channel-reduction convolution, are combined with the upsampled LRMS image to produce the final fused output. For training optimization, we select the \( l_{1} \) loss function since it is sufficient \mbox{to match the model performance:}
\begin{equation} L_{S1}(\Theta)=\frac{1}{N}\sum_{i=1}^{N}||F_{\Theta}( \hat{M}_{L}^{(i)},A^{(i)},M_H^{(i)} )-M_H^{(i)}||_{1}, \end{equation}

\noindent where \(\hat{M}_{L}^{(i)}\), \(A^{(i)}\), and \(M_H^{(i)}\) are the i-th upsampled LRMS, PAN, and GT training images. \(N\) is the number of training examples and \( ||\cdot||_{1}\) defines the \( l_{1} \) norm, where \(||X||_1 = \sum_{i,j} |X_{i,j}|\) for tensor \(X\). \( F_{\Theta} \) represents the SSFE and DGNet \mbox{with learnable parameters \( \Theta \).}

\begin{table*}[!t]
\caption{Result on the WV3 and QB reduced-resolution and full-resolution datasets. (\textbf{Bold}: best; \underline{Underline}: second best)}
\centering
\renewcommand{\arraystretch}{1.36}
\setlength{\tabcolsep}{4pt}
\begin{tabular}{c|c|cccc|ccc}
\hline
\hline
Dataset & Method & \multicolumn{4}{c|}{Reduced-Resolution} & \multicolumn{3}{c}{Full-Resolution} \\
\cline{3-9}
& & SAM(\ensuremath{\pm}std)\ensuremath{\downarrow} & ERGAS(\ensuremath{\pm}std)\ensuremath{\downarrow} & Q\(2^{n}\)(\ensuremath{\pm}std)\ensuremath{\uparrow} & SCC(\ensuremath{\pm}std)\ensuremath{\uparrow} & D$_{\lambda}$(\ensuremath{\pm}std)\ensuremath{\downarrow} & D$_s$(\ensuremath{\pm}std)\ensuremath{\downarrow} & QNR(\ensuremath{\pm}std)\ensuremath{\uparrow} \\
\hline
& BDSD-PC \cite{Vivone_2019}& 5.4675\ensuremath{\pm}1.7185 & 4.6549\ensuremath{\pm}1.4667 & 0.8117\ensuremath{\pm}0.1063 & 0.9049\ensuremath{\pm}0.0419 & 0.0625\ensuremath{\pm}0.0235 & 0.0730\ensuremath{\pm}0.0356 & 0.8698\ensuremath{\pm}0.0531 \\
& MTF-GLP-FS \cite{Vivone_Restaino_Chanussot_2018}& 5.3233\ensuremath{\pm}1.6548 & 4.6452\ensuremath{\pm}1.4441 & 0.8177\ensuremath{\pm}0.1014 & 0.8984\ensuremath{\pm}0.0466 & 0.0206\ensuremath{\pm}0.0082 & 0.0630\ensuremath{\pm}0.0284 & 0.9180\ensuremath{\pm}0.0346 \\
& BT-H \cite{lolli2017haze}& 4.8985\ensuremath{\pm}1.3028 & 4.5150\ensuremath{\pm}1.3315 & 0.8182\ensuremath{\pm}0.1019 & 0.9240\ensuremath{\pm}0.0243 & 0.0574\ensuremath{\pm}0.0232 & 0.0810\ensuremath{\pm}0.0374 & 0.8670\ensuremath{\pm}0.0540 \\
& PNN \cite{Masi_Cozzolino_Verdoliva_Scarpa_2016}& 3.6798\ensuremath{\pm}0.7625 & 2.6819\ensuremath{\pm}0.6475 & 0.8929\ensuremath{\pm}0.0923 & 0.9761\ensuremath{\pm}0.0075 & 0.0213\ensuremath{\pm}0.0080 & 0.0428\ensuremath{\pm}0.0147 & 0.9369\ensuremath{\pm}0.0212 \\
& DiCNN \cite{He_Rao_Li_Chanussot_Plaza_Zhu_Li_2019}& 3.5929\ensuremath{\pm}0.7623 & 2.6733\ensuremath{\pm}0.6627 & 0.9004\ensuremath{\pm}0.0871 & 0.9763\ensuremath{\pm}0.0072 & 0.0362\ensuremath{\pm}0.0111 & 0.0462\ensuremath{\pm}0.0175 & 0.9195\ensuremath{\pm}0.0258 \\
& MSDCNN \cite{Wei_Yuan_Meng_Shen_Zhang_Ng_2017}& 3.7773\ensuremath{\pm}0.8032 & 2.7608\ensuremath{\pm}0.6884 & 0.8900\ensuremath{\pm}0.0900 & 0.9741\ensuremath{\pm}0.0076 & 0.0230\ensuremath{\pm}0.0091 & 0.0467\ensuremath{\pm}0.0199 & 0.9316\ensuremath{\pm}0.0271 \\
& FusionNet \cite{Deng_Vivone_Jin_Chanussot_2021}& 3.3252\ensuremath{\pm}0.6978 & 2.4666\ensuremath{\pm}0.6446 & 0.9044\ensuremath{\pm}0.0904 & 0.9807\ensuremath{\pm}0.0069 & 0.0239\ensuremath{\pm}0.0090 & 0.0364\ensuremath{\pm}0.0137 & 0.9406\ensuremath{\pm}0.0197 \\
WV3 & LAGConv \cite{Jin_Zhang_Jiang_Vivone_Deng_2022}& 3.1042\ensuremath{\pm}0.5585 & 2.2999\ensuremath{\pm}0.6128 & 0.9098\ensuremath{\pm}0.0907 & 0.9838\ensuremath{\pm}0.0068 & 0.0368\ensuremath{\pm}0.0148 & 0.0418\ensuremath{\pm}0.0152 & 0.9230\ensuremath{\pm}0.0247 \\
& MMNet \cite{yan2022mmnet}& 3.0844\ensuremath{\pm}0.6398 & 2.3428\ensuremath{\pm}0.6260 & 0.9155\ensuremath{\pm}0.0855 & 0.9829\ensuremath{\pm}0.0056 & 0.0540\ensuremath{\pm}0.0232 & 0.0336\ensuremath{\pm}0.0115 & 0.9143\ensuremath{\pm}0.0281 \\
& DCFNet \cite{Wu_Huang_Deng_Zhang_2021}& 3.0264\ensuremath{\pm}0.7397 & 2.1588\ensuremath{\pm}0.4563 & 0.9051\ensuremath{\pm}0.0881 & \underline{0.9861\ensuremath{\pm}0.0038} & 0.0781\ensuremath{\pm}0.0812 & 0.0508\ensuremath{\pm}0.0342 & 0.8771\ensuremath{\pm}0.1005 \\
& PanDiff \cite{Meng_Shi_Li_Zhang_2023}& 3.2968\ensuremath{\pm}0.6010 & 2.4667\ensuremath{\pm}0.5837 & 0.8980\ensuremath{\pm}0.0880 & 0.9800\ensuremath{\pm}0.0063 & 0.0273\ensuremath{\pm}0.0123 & 0.0542\ensuremath{\pm}0.0264 & 0.9203\ensuremath{\pm}0.0360 \\
& HFIN \cite{HFIN} & 3.0876\ensuremath{\pm}0.6348 & 2.3062\ensuremath{\pm}0.5837 & 0.9116\ensuremath{\pm}0.0889 & 0.9835\ensuremath{\pm}0.0060 & 0.0249\ensuremath{\pm}0.0082 & 0.0425\ensuremath{\pm}0.0174 & 0.9338\ensuremath{\pm}0.0238 \\
& CANNet \cite{duan2024} & \underline{2.9304\ensuremath{\pm}0.5933} & \underline{2.1583\ensuremath{\pm}0.5150} & \underline{0.9199\ensuremath{\pm}0.0845} & 0.9854\ensuremath{\pm}0.0059 & \underline{0.0196\ensuremath{\pm}0.0083} & \textbf{0.0301\ensuremath{\pm}0.0074} & \textbf{0.9514\ensuremath{\pm}0.0136} \\
& DiGAConv (ours) & \textbf{2.8732\ensuremath{\pm}0.5923} & \textbf{2.1098\ensuremath{\pm}0.5149} & \textbf{0.9209\ensuremath{\pm}0.0888} & \textbf{0.9868\ensuremath{\pm}0.0047} & \textbf{0.0195\ensuremath{\pm}0.0068} & \underline{0.0335\ensuremath{\pm}0.0134} & \underline{0.9467\ensuremath{\pm}0.0187} \\
\hline
& BDSD-PC \cite{Vivone_2019} & 8.2620\ensuremath{\pm}2.0497 & 7.5420\ensuremath{\pm}0.8138 & 0.8323\ensuremath{\pm}0.1013 & 0.9030\ensuremath{\pm}0.0181 & 0.1975\ensuremath{\pm}0.0334 & 0.1636\ensuremath{\pm}0.0483 & 0.6722\ensuremath{\pm}0.0577 \\
& MTF-GLP-FS \cite{Vivone_Restaino_Chanussot_2018} & 8.1131\ensuremath{\pm}1.9553 & 7.5102\ensuremath{\pm}0.7926 & 0.8296\ensuremath{\pm}0.0905 & 0.8998\ensuremath{\pm}0.0196 & 0.0489\ensuremath{\pm}0.0149 & 0.1383\ensuremath{\pm}0.0238 & 0.8199\ensuremath{\pm}0.0340 \\
& BT-H \cite{lolli2017haze} & 7.1943\ensuremath{\pm}1.5523 & 7.4008\ensuremath{\pm}0.8378 & 0.8326\ensuremath{\pm}0.0880 & 0.9156\ensuremath{\pm}0.0152 & 0.2300\ensuremath{\pm}0.0718 & 0.1648\ensuremath{\pm}0.0167 & 0.6434\ensuremath{\pm}0.0645 \\
& PNN \cite{Masi_Cozzolino_Verdoliva_Scarpa_2016} & 5.2054\ensuremath{\pm}0.9625 & 4.4722\ensuremath{\pm}0.3734 & 0.9180\ensuremath{\pm}0.0938 & 0.9711\ensuremath{\pm}0.0123 & 0.0569\ensuremath{\pm}0.0112 & 0.0624\ensuremath{\pm}0.0239 & 0.8844\ensuremath{\pm}0.0304 \\
& DiCNN \cite{He_Rao_Li_Chanussot_Plaza_Zhu_Li_2019} & 5.3795\ensuremath{\pm}1.0266 & 5.1354\ensuremath{\pm}0.4876 & 0.9042\ensuremath{\pm}0.0942 & 0.9621\ensuremath{\pm}0.0133 & 0.0924\ensuremath{\pm}0.0143 & 0.1067\ensuremath{\pm}0.0210 & 0.8114\ensuremath{\pm}0.0310 \\
& MSDCNN \cite{Wei_Yuan_Meng_Shen_Zhang_Ng_2017} & 5.1471\ensuremath{\pm}0.9342 & 4.3828\ensuremath{\pm}0.3400 & 0.9188\ensuremath{\pm}0.0966 & 0.9689\ensuremath{\pm}0.0121 & 0.0602\ensuremath{\pm}0.0150 & 0.0667\ensuremath{\pm}0.0289 & 0.8774\ensuremath{\pm}0.0388 \\
& FusionNet \cite{Deng_Vivone_Jin_Chanussot_2021} & 4.9226\ensuremath{\pm}0.9077 & 4.1594\ensuremath{\pm}0.3212 & 0.9252\ensuremath{\pm}0.0902 & 0.9755\ensuremath{\pm}0.0104 & 0.0586\ensuremath{\pm}0.0189 & 0.0522\ensuremath{\pm}0.0088 & 0.8922\ensuremath{\pm}0.0219 \\
QB & LAGConv \cite{Jin_Zhang_Jiang_Vivone_Deng_2022} & 4.5473\ensuremath{\pm}0.8296 & 3.8259\ensuremath{\pm}0.4196 & 0.9335\ensuremath{\pm}0.0878 & 0.9807\ensuremath{\pm}0.0091 & 0.0844\ensuremath{\pm}0.0238 & 0.0676\ensuremath{\pm}0.0136 & 0.8536\ensuremath{\pm}0.0178 \\
& MMNet \cite{yan2022mmnet} & 4.5568\ensuremath{\pm}0.7285 & 3.6669\ensuremath{\pm}0.3036 & 0.9337\ensuremath{\pm}0.0941 & \underline{0.9829\ensuremath{\pm}0.0070} & 0.0890\ensuremath{\pm}0.0512 & 0.0972\ensuremath{\pm}0.0382 & 0.8225\ensuremath{\pm}0.0319 \\
& DCFNet \cite{Wu_Huang_Deng_Zhang_2021} & 4.5383\ensuremath{\pm}0.7397 & 3.8315\ensuremath{\pm}0.2915 & 0.9325\ensuremath{\pm}0.0903 & 0.9741\ensuremath{\pm}0.0101 & 0.0454\ensuremath{\pm}0.0147 & 0.1239\ensuremath{\pm}0.0269 & 0.8360\ensuremath{\pm}0.0158 \\
& PanDiff \cite{Meng_Shi_Li_Zhang_2023} & 4.5754\ensuremath{\pm}0.7359 & 3.7422\ensuremath{\pm}0.3099 & 0.9345\ensuremath{\pm}0.0902 & 0.9818\ensuremath{\pm}0.0089 & 0.0587\ensuremath{\pm}0.0223 & 0.0642\ensuremath{\pm}0.0252 & 0.8813\ensuremath{\pm}0.0417 \\
& HFIN \cite{HFIN} & 4.5416\ensuremath{\pm}0.8051 & 3.8131\ensuremath{\pm}0.3217 & 0.9344\ensuremath{\pm}0.0845 & 0.9796\ensuremath{\pm}0.0097 & 0.0666\ensuremath{\pm}0.0252 & 0.0784\ensuremath{\pm}0.0185 & 0.8600\ensuremath{\pm}0.0183 \\
& CANNet \cite{duan2024} & \underline{4.5074\ensuremath{\pm}0.8353} & \underline{3.6526\ensuremath{\pm}0.3275} & \underline{0.9372\ensuremath{\pm}0.0834} & 0.9819\ensuremath{\pm}0.0080 & \underline{0.0370\ensuremath{\pm}0.0129} & \underline{0.0499\ensuremath{\pm}0.0092} & \underline{0.9152\ensuremath{\pm}0.0124} \\
& DiGAConv (ours) & \textbf{4.3307\ensuremath{\pm}0.7749} & \textbf{3.5653\ensuremath{\pm}0.3167} & \textbf{0.9381\ensuremath{\pm}0.0839} & \textbf{0.9836\ensuremath{\pm}0.0084} & \textbf{0.0358\ensuremath{\pm}0.0193} & \textbf{0.0340\ensuremath{\pm}0.0079} & \textbf{0.9315\ensuremath{\pm}0.0225} \\
\hline
\hline
\end{tabular}
\label{wv3}
\end{table*}

 \noindent\textbf{(2) Stage S2: Pretraining for Guidance Fitting.} This stage comprises the SSFE and DM modules, as illustrated in Fig. \ref{fig:overview}(c). With the input unchanged, the weights of SSFE obtained in S1 are frozen. The obtained \( G \in \mathbb{R}^{ K^2C_{h}} \) is fed  into DM for sampling \( \hat{G_{T}} \in \mathbb{R}^{ K^2C_{h}} \), which can be depicted as: 
\begin{equation} \hat{G_T} = \sqrt{\bar{\alpha}_T} G + \sqrt{1 - \bar{\alpha}_T} \epsilon, \end{equation}
where T denotes the total number of iterations, and the parameters \( \epsilon \), \( \bar{\alpha} \), and \( \alpha \) are defined in Eq. (\ref{eq:1}) and Eq. (\ref{eq:2}). 

In the reverse process, our DM performs the denoising iteration from the T-th time step to obtain \( \hat{G} \in \mathbb{R}^{ K^2C_{h}} \). The denoising process is described as:
\begin{equation} \hat{G_{t-1}}=\frac{\sqrt{\bar{\alpha}_{t-1}} \beta_t}{1 - \bar{\alpha}_t}\hat{G_{0}}+\frac{\sqrt{\alpha_t} (1 - \bar{\alpha}_{t-1})}{1 - \bar{\alpha}_t}\hat{G_{t}}, \end{equation}
\noindent where \( \hat{G}_0 \) represents the model's prediction of \( G \), generated by a denoising network composed of linear layers and \( \mathrm{LeakyReLU} \) layers. The input for the denoising process is formed by concatenating three components: the DM condition, the current noisy guidance state \(\hat{G}_t\), and the current time step. The condition \(C\) is derived as follows:
\begin{equation} C=f_{c}(\mathrm{Concat}(\hat{M}_{L},A))\in \mathbb{R}^{C_{h}}, \end{equation}
where \( f_{c}(\cdot) \) represents the Condition Global Feature Encoder (CGFE), which shares a similar structure with SSFE, as shown in Fig. \ref{fig:overview}(f). However, CGFE employs global max pooling to reduce spatial dimensions to \(1 \times 1\), yielding a condition size of \(C_h\). This places greater emphasis on spectral information and less on spatial aspects, thereby avoiding interference with the inherent spatial insights of the DM. The denoising network consists of two linear layers with input-output channel dimensions of \((K^2C_{h}+C_{h}+1) \times K^2C_{h}\) and \(K^2C_{h} \times K^2C_{h}\), respectively. The pretraining process in S2 makes use of an \( l_{1} \) loss function to effectively minimize the reconstruction discrepancy between \( G \) and \( \hat{G} \):
\setlength{\abovedisplayskip}{6pt}
\setlength{\belowdisplayskip}{6pt}
\begin{equation} 
L_{S2}(\theta)=\frac{1}{N}\sum_{i=1}^{N}||{\hat{G}}^{(i)}-G^{(i)}||_{1}, 
\end{equation}
\noindent where \( \theta \) denotes the learnable parameters of DM.
\setlength{\parskip}{0pt plus 0.2pt}

\noindent\textbf{(3) Stage S3: Training for DGNet Optimization.} As shown in Fig. \ref{fig:overview}(d), during this final training stage, the weights of SSFE and DM are frozen based on the results of S2. The guidance \( \hat{G} \), generated by the DM, is fed into DGNet while keeping the input unchanged. At this stage, only the learnable parameters of DGNet are optimized through backpropagation, using the same \(l_1\) \mbox{reconstruction loss as S1.}
\setlength{\parskip}{0pt plus 0.2pt}

\subsection{Inference}
During the inference phase, as illustrated in Fig. \ref{fig:overview}(d), only the DM is utilized to generate the guidance. Since the GT is unavailable, the initial guidance $\mathbf{G}$ derived from the SSFE is replaced with random Gaussian noise $\epsilon$, which undergoes iterative denoising through the reverse diffusion process. The resulting $\hat{\mathbf{G}}$ then guides the DGNet to generate \mbox{the final HRMS image.}
\setlength{\parskip}{0pt plus 0.2pt}

\section{Experiments}
\subsection{Implementation Details}
For DGNet, the default configuration includes 10 DiRBs, with DiGAConv channels set to 64 and kernel size to $K \times K$ (where $K=3$). During pretraining, the initial learning rate, number of epochs, and batch size are set to \( 1 \times 10^{-4} \), 300, and 32, respectively. The learning rate is reduced to 10\(\%\) of its original value after 200 epochs. In the DM module, the total number of timesteps \(T\) is set to 4, with \( \beta_t \) linearly increasing from 0.1 to 0.99. During the training stage, for reduced-resolution data, only 25 epochs are required with a learning rate of \( 1 \times 10^{-5} \). For full-resolution data, 150 epochs are needed with a learning rate of \( 1 \times 10^{-4} \) due to slower convergence. All models are implemented with PyTorch with the AdamW optimizer on \mbox{NVIDIA GeForce RTX 3090.}

\begin{figure*}[!t]
    \centering
    \includegraphics[width=1\linewidth,trim=85bp 4bp 82bp 0bp,clip]{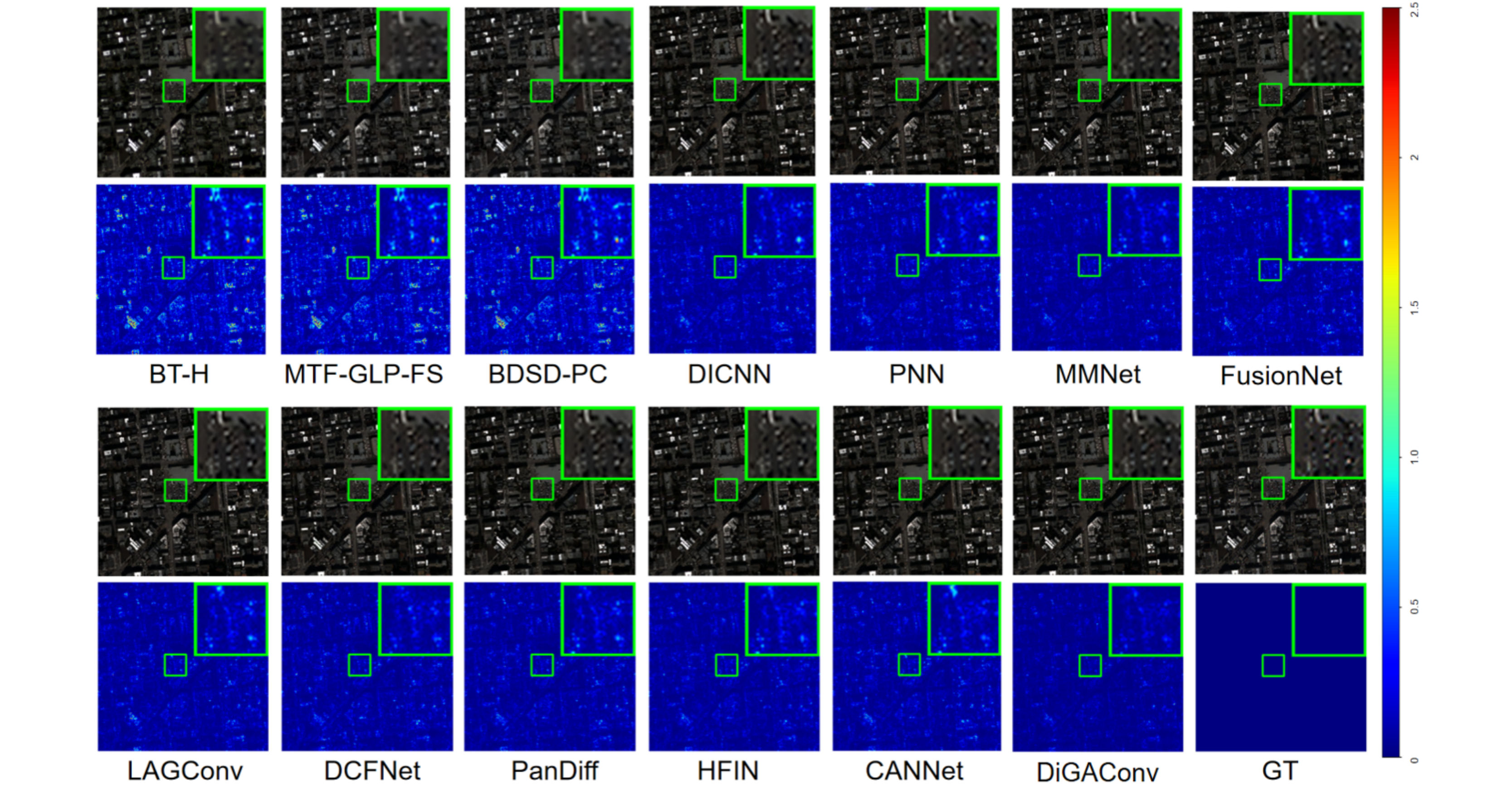}
    \caption{Qualitative comparison on the reduced resolution QB dataset. The first and third rows show RGB outputs; the second and fourth rows show residuals relative to ground truth. }
    \label{qbvisual}
\end{figure*}

\begin{table*}[!t]
\caption{Result on the GF2 reduced-resolution and full-resolution datasets. (\textbf{Bold}: best; \underline{Underline}: second best)}
\renewcommand{\arraystretch}{1.48}
\centering
\begin{tabular}{c|cccc|ccc}
\hline
\hline
Method & \multicolumn{4}{c|}{Reduced-Resolution} & \multicolumn{3}{c}{Full-Resolution} \\
\cline{2-8}
& SAM(\ensuremath{\pm}std)\ensuremath{\downarrow} & ERGAS(\ensuremath{\pm}std)\ensuremath{\downarrow} & Q\(2^{n}\)(\ensuremath{\pm}std)\ensuremath{\uparrow} & SCC(\ensuremath{\pm}std)\ensuremath{\uparrow} & D$_{\lambda}$(\ensuremath{\pm}std)\ensuremath{\downarrow} & D$_s$(\ensuremath{\pm}std)\ensuremath{\downarrow} & QNR(\ensuremath{\pm}std)\ensuremath{\uparrow} \\
\hline
BDSD-PC \cite{Vivone_2019} & 1.7110\ensuremath{\pm}0.3210 & 1.7025\ensuremath{\pm}0.4056 & \textbf{0.9932\ensuremath{\pm}0.0308} & 0.9448\ensuremath{\pm}0.0166 & 0.0759\ensuremath{\pm}0.0301 & 0.1548\ensuremath{\pm}0.0280 & 0.7812\ensuremath{\pm}0.0409 \\
MTF-GLP-FS \cite{Vivone_Restaino_Chanussot_2018} & 1.6757\ensuremath{\pm}0.3457 & 1.6023\ensuremath{\pm}0.3545 & 0.8914\ensuremath{\pm}0.0256 & 0.9390\ensuremath{\pm}0.0197 & 0.0336\ensuremath{\pm}0.0129 & 0.1404\ensuremath{\pm}0.0277 & 0.8309\ensuremath{\pm}0.0334 \\
BT-H \cite{lolli2017haze} & 1.6810\ensuremath{\pm}0.3168 & 1.5524\ensuremath{\pm}0.3642 & 0.9089\ensuremath{\pm}0.0292 & 0.9508\ensuremath{\pm}0.0150 & 0.0602\ensuremath{\pm}0.0232 & 0.1313\ensuremath{\pm}0.0193 & 0.8165\ensuremath{\pm}0.0305 \\
\hline
PNN \cite{Masi_Cozzolino_Verdoliva_Scarpa_2016} & 1.0477\ensuremath{\pm}0.2264 & 1.0572\ensuremath{\pm}0.2355 & 0.9604\ensuremath{\pm}0.0100 & 0.9772\ensuremath{\pm}0.0054 & 0.0367\ensuremath{\pm}0.0291 & 0.0943\ensuremath{\pm}0.0224 & 0.8726\ensuremath{\pm}0.0373 \\
DiCNN \cite{He_Rao_Li_Chanussot_Plaza_Zhu_Li_2019} & 1.0525\ensuremath{\pm}0.2310 & 1.0812\ensuremath{\pm}0.2510 & 0.9594\ensuremath{\pm}0.0101 & 0.9771\ensuremath{\pm}0.0058 & 0.0413\ensuremath{\pm}0.0128 & 0.0992\ensuremath{\pm}0.0131 & 0.8636\ensuremath{\pm}0.0165 \\
MSDCNN \cite{Wei_Yuan_Meng_Shen_Zhang_Ng_2017} & 1.0472\ensuremath{\pm}0.2210 & 1.0413\ensuremath{\pm}0.2309 & 0.9612\ensuremath{\pm}0.0108 & 0.9782\ensuremath{\pm}0.0050 & 0.0269\ensuremath{\pm}0.0131 & 0.0730\ensuremath{\pm}0.0093 & 0.9020\ensuremath{\pm}0.0128 \\
FusionNet \cite{Deng_Vivone_Jin_Chanussot_2021} & 0.9735\ensuremath{\pm}0.2117 & 0.9878\ensuremath{\pm}0.2222 & 0.9641\ensuremath{\pm}0.0093 & 0.9806\ensuremath{\pm}0.0049 & 0.0400\ensuremath{\pm}0.0126 & 0.1013\ensuremath{\pm}0.0134 & 0.8628\ensuremath{\pm}0.0184 \\
LAGConv \cite{Jin_Zhang_Jiang_Vivone_Deng_2022} & 0.7859\ensuremath{\pm}0.1478 & 0.6869\ensuremath{\pm}0.1125 & 0.9804\ensuremath{\pm}0.0085 & 0.9906\ensuremath{\pm}0.0019 & 0.0324\ensuremath{\pm}0.0130 & 0.0792\ensuremath{\pm}0.0136 & 0.8910\ensuremath{\pm}0.0204 \\
MMNet \cite{yan2022mmnet} & 0.9929\ensuremath{\pm}0.1411 & 0.8117\ensuremath{\pm}0.1185 & 0.9690\ensuremath{\pm}0.0204 & 0.9859\ensuremath{\pm}0.0024 & 0.0428\ensuremath{\pm}0.0300 & 0.1033\ensuremath{\pm}0.0129 & 0.8583\ensuremath{\pm}0.0269 \\
DCFNet \cite{Wu_Huang_Deng_Zhang_2021} & 0.8896\ensuremath{\pm}0.1577 & 0.8061\ensuremath{\pm}0.1369 & 0.9727\ensuremath{\pm}0.0100 & 0.9853\ensuremath{\pm}0.0024 & 0.0234\ensuremath{\pm}0.0116 & 0.0659\ensuremath{\pm}0.0096 & 0.9122\ensuremath{\pm}0.0119 \\
PanDiff \cite{Meng_Shi_Li_Zhang_2023} & 0.8881\ensuremath{\pm}0.1197 & 0.7461\ensuremath{\pm}0.1032 & 0.9792\ensuremath{\pm}0.0097 & 0.9887\ensuremath{\pm}0.0020 & 0.0265\ensuremath{\pm}0.0195 & 0.0729\ensuremath{\pm}0.0103 & 0.9025\ensuremath{\pm}0.0209 \\
HFIN \cite{HFIN}& 0.8427\ensuremath{\pm}0.1475 & 0.7347\ensuremath{\pm}0.1260 & 0.9774\ensuremath{\pm}0.0113 & 0.9895\ensuremath{\pm}0.0021 & 0.0272\ensuremath{\pm}0.0151 & \underline{0.0620\ensuremath{\pm}0.0093} & 0.9124\ensuremath{\pm}0.0176 \\
CANNet \cite{duan2024} & \underline{0.7075\ensuremath{\pm}0.1480} & \underline{0.6299\ensuremath{\pm}0.1282} & 0.9828\ensuremath{\pm}0.0065 & \textbf{0.9921\ensuremath{\pm}0.0018} & \underline{0.0194\ensuremath{\pm}0.0101} & 0.0630\ensuremath{\pm}0.0094 & \underline{0.9192\ensuremath{\pm}0.0113} \\
DiGAConv (ours) & \textbf{0.6875\ensuremath{\pm}0.1348} & \textbf{0.6241\ensuremath{\pm}0.1167} & \underline{0.9832\ensuremath{\pm}0.0083} & \underline{0.9918\ensuremath{\pm}0.0021} & \textbf{0.0193\ensuremath{\pm}0.0099} & \textbf{0.0590\ensuremath{\pm}0.0106} & \textbf{0.9229\ensuremath{\pm}0.0137} \\
\hline
\hline
\end{tabular}
\label{gf2}
\end{table*}

\subsection{Datasets and Metrics}
To demonstrate the effectiveness of our network, we adopted a series of pansharpening datasets from the \textit{PanCollection}\footnote{https://liangjiandeng.github.io/PanCollection.html.} repository, including WorldView-3 (WV3), GaoFen-2 (GF2), and QuickBird (QB) satellite data. Following Wald's protocol, we simulate 12580 PAN/MS/GT image pairs for WV3, with sizes of \(64 \times 64 \times 1\), \(16 \times 16 \times 8\) and \(64 \times 64 \times 8\). For QB and GF2, 10000 and 20000 PAN/MS/GT image pairs are respectively simulated with sizes of \(64 \times 64 \times 1\), \(16 \times 16 \times 4\) and \(64 \times 64 \times 4\). All datasets were split into training, validation, and testing sets at a ratio of 70\%/20\%/10\%. 

\begin{figure*}[!t]
    \centering
    \includegraphics[width=1\linewidth,trim=75bp 4bp 75bp 0bp,clip]{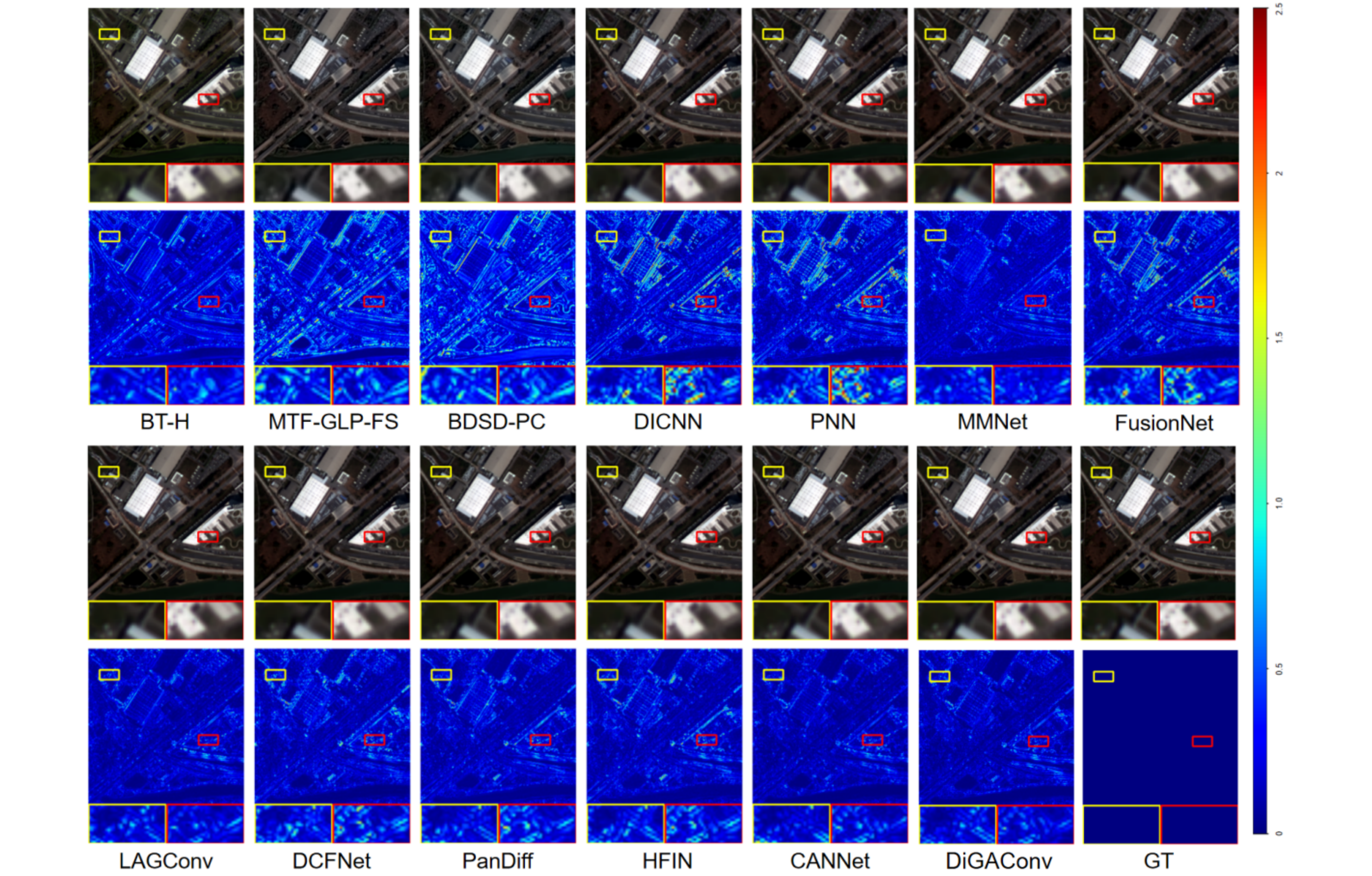}
    \caption{Qualitative comparison on the reduced resolution GF2 dataset. The first and third rows show RGB outputs; the second and fourth rows show residuals relative to ground truth. }
    \label{gf2visual}
\end{figure*}

\begin{table*}[!t]
    \caption{Generalization quantitative comparisons of DL-based methods on the WV2 dataset.}
    \renewcommand{\arraystretch}{1.5}
    \centering
    \footnotesize\setlength{\tabcolsep}{1.8pt}
    \scalebox{1}{
    \begin{tabular}{c|cccc|ccc}
        \hline
        \hline
        Method & SAM(\ensuremath{\pm}std)\ensuremath{\downarrow} & ERGAS(\ensuremath{\pm}std)\ensuremath{\downarrow} & Q\(2^{n}\)(\ensuremath{\pm}std)\ensuremath{\uparrow} & SCC(\ensuremath{\pm}std)\ensuremath{\uparrow} & Params(M) & GFLOPS & Runtime(s)\\ 
        \hline
        PNN \cite{Masi_Cozzolino_Verdoliva_Scarpa_2016} & 7.1158\ensuremath{\pm}1.6812 & 5.6152\ensuremath{\pm}0.9431 & 0.7619\ensuremath{\pm}0.0928 & 0.8782\ensuremath{\pm}0.0175 & 0.10 & 0.30 & 0.04\\
        DiCNN \cite{He_Rao_Li_Chanussot_Plaza_Zhu_Li_2019} & 6.9216\ensuremath{\pm}0.7898 & 6.2507\ensuremath{\pm}0.5745 & 0.7205\ensuremath{\pm}0.0746 & 0.8552\ensuremath{\pm}0.0289 & 0.04 & 0.19 & 0.08\\
        MSDCNN \cite{Wei_Yuan_Meng_Shen_Zhang_Ng_2017} & 6.0064\ensuremath{\pm}0.6377 & 4.7438\ensuremath{\pm}0.4939 & 0.8241\ensuremath{\pm}0.0799 & 0.8972\ensuremath{\pm}0.0109 & 0.23 & 0.94 & 0.11\\
        FusionNet \cite{Deng_Vivone_Jin_Chanussot_2021} & 6.4257\ensuremath{\pm}0.8602 & 5.1363\ensuremath{\pm}0.5151 & 0.7961\ensuremath{\pm}0.0737 & 0.8746\ensuremath{\pm}0.0134 & 0.08 & 0.32 & 0.06\\
        LAGConv \cite{Jin_Zhang_Jiang_Vivone_Deng_2022} & 6.9545\ensuremath{\pm}0.4739 & 5.3262\ensuremath{\pm}0.3185 & 0.8054\ensuremath{\pm}0.0837 & 0.9125\ensuremath{\pm}0.0101 & 0.15 & 0.54 & 1.38\\
        MMNet \cite{yan2022mmnet} & 6.6109\ensuremath{\pm}0.3209 & 5.2213\ensuremath{\pm}0.2133 & 0.8143\ensuremath{\pm}0.0790 & 0.9136\ensuremath{\pm}0.0201 & 0.10 & 11.73 & 0.38\\
        DCFNet \cite{Wu_Huang_Deng_Zhang_2021} & 5.6194\ensuremath{\pm}0.6039 & 4.4887\ensuremath{\pm}0.3764 & 0.8292\ensuremath{\pm}0.0815 & 0.9154\ensuremath{\pm}0.0083 & 0.77 & 3.46 & 0.55\\
        PanDiff \cite{Meng_Shi_Li_Zhang_2023} & 5.7832\ensuremath{\pm}0.6392 & 4.7454\ensuremath{\pm}0.2642 & 0.8177\ensuremath{\pm}0.0811 & 0.9123\ensuremath{\pm}0.0109 & 45.33 & 14.83 & 261.41\\
        HFIN \cite{HFIN} & \textbf{5.4666\ensuremath{\pm}0.6813} & \textbf{4.4268\ensuremath{\pm}0.4494} & 0.8258\ensuremath{\pm}0.0892 & 0.9178\ensuremath{\pm}0.0077 & 0.15 & 1.81 & 0.28\\
        CANNet \cite{duan2024} & \underline{5.4834\ensuremath{\pm}0.6760} & 4.4423\ensuremath{\pm}0.4418 & \underline{0.8332\ensuremath{\pm}0.0867} & \underline{0.9185\ensuremath{\pm}0.0098} & 0.87 & 2.41 & 0.41\\
        DiGAConv (ours) & 5.5684\ensuremath{\pm}0.6572 & \underline{4.4343\ensuremath{\pm}0.4699} & \textbf{0.8445\ensuremath{\pm}0.0850} & \textbf{0.9194\ensuremath{\pm}0.0061} & 0.76 & 2.56 & 0.34\\ 
        \hline
        \hline
    \end{tabular}}
    \label{wv2}
\end{table*}

The quality evaluation is conducted at both reduced and full resolutions to comprehensively assess the performance of the proposed method. For reduced-resolution data, four metrics are employed: the spatial correlation coefficient (SCC), the Spectral Angle Mapper (SAM) \cite{SAM}, the Erreur Relative Globale Adimensionnelle de Synth\`{e}se  (ERGAS) \cite{ERGAS}, and the hypercomplex image quality indices for 4-band (Q4) and 8-band data (Q8) \cite{Q8}. For the full-resolution data, the evaluation relies on the Quality with No Reference (QNR) \cite{alparone2008qnr}, the Spatial Distortion Index \( D_s \) and the \mbox{Spectral Distortion Index \( D_\lambda \).} 

\begin{figure*}[!t]
    \centering
    \includegraphics[width=1\linewidth]{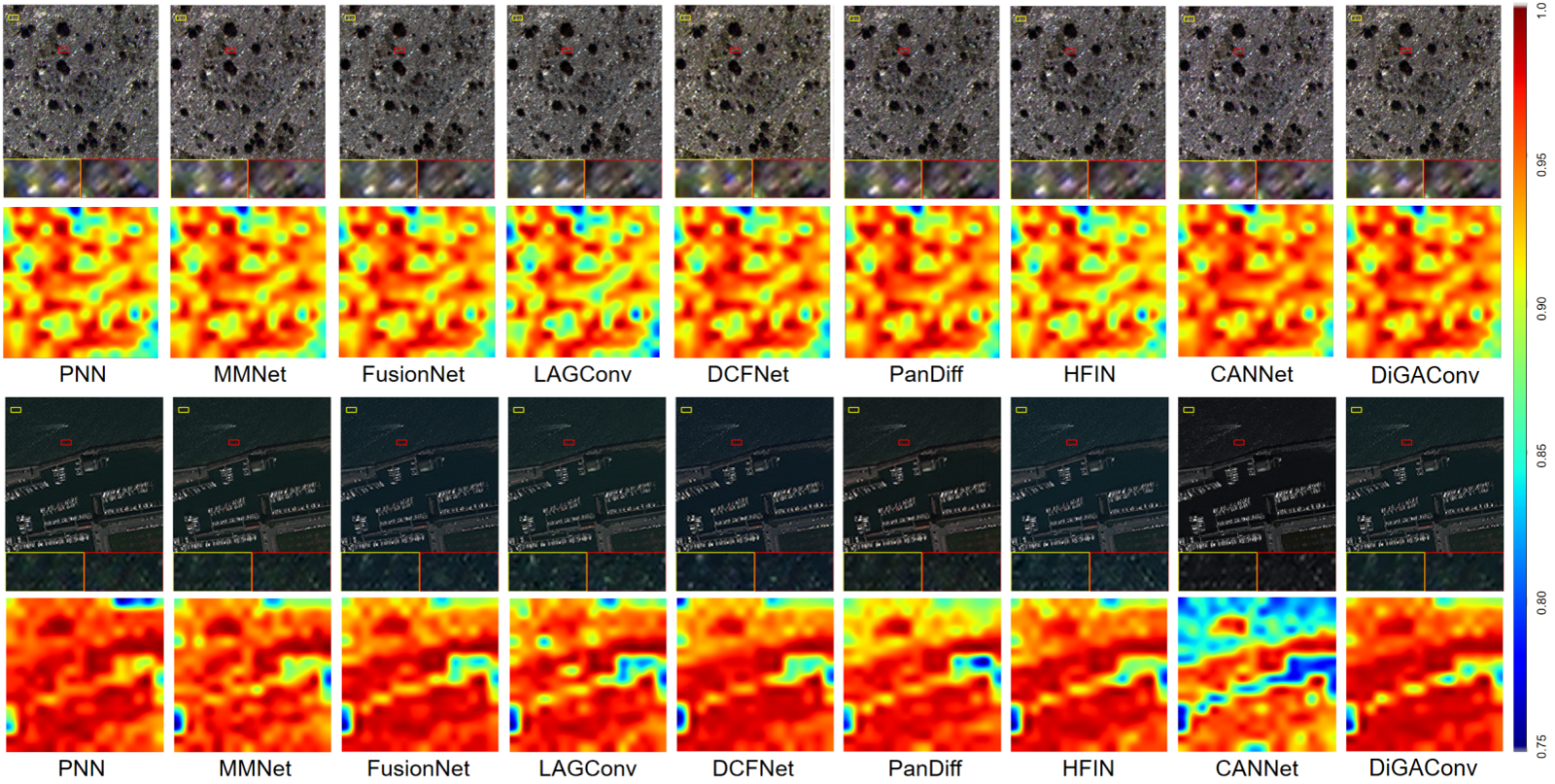}
    \caption{Qualitative comparison of nine DL-based methods on the full-resolution WV3 and QB datasets. The first and third rows show RGB outputs; the second and fourth rows show corresponding HQNR maps, with higher values indicating better quality.}
    \label{wv3qbfullvisual}
\end{figure*}

\subsection{Comparison with the State of the Art}
To evaluate the performance of our model, we conducted comprehensive comparisons with multiple SOTA pansharpening methods. On the traditional side, we included three methods: BDSD-PC \cite{Vivone_2019}, MTF-GLP-FS \cite{Vivone_Restaino_Chanussot_2018}, and BT-H \cite{lolli2017haze}. On the deep learning front, we compared our model against ten methods: PNN \cite{Masi_Cozzolino_Verdoliva_Scarpa_2016}, DiCNN \cite{He_Rao_Li_Chanussot_Plaza_Zhu_Li_2019}, MSDCNN \cite{Wei_Yuan_Meng_Shen_Zhang_Ng_2017}, FusionNet \cite{Deng_Vivone_Jin_Chanussot_2021}, LAGConv \cite{Jin_Zhang_Jiang_Vivone_Deng_2022}, MMNet \cite{yan2022mmnet}, DCFNet \cite{Wu_Huang_Deng_Zhang_2021}, PanDiff \cite{Meng_Shi_Li_Zhang_2023}, HFIN \cite{HFIN}, and CANNet \cite{duan2024}.

\noindent\textbf{Results on Reduced-Resolution Examples.} Tab. \ref{wv3} shows the quantitative results of different methods on the WV3 dataset with 8 bands and the QB dataset with 4 bands. Additionally, we conducted identical experiments on the GF2 dataset, as detailed in Tab. \ref{gf2}. Our method achieves the lowest SAM and ERGAS on each dataset, with competitive quality-index and SCC results. Notably, on the QB dataset, our method outperforms existing DL-based approaches, achieving SOTA performance. Fig. \ref{qbvisual} and Fig. \ref{gf2visual} visually compare the fused results and error maps of different methods on the reduced-resolution QB and GF2 datasets, respectively, with specific regions \mbox{magnified for closer inspection.}

\begin{table}[t]
    \caption{Guidance distribution consistency analysis on WV3 validation set. Small $E_{\text{rec}}$ and high similarity indicate successful approximation of GT guidance by the diffusion model.}
    \centering\renewcommand{\arraystretch}{1.45}
    \footnotesize\setlength{\tabcolsep}{1.8pt}
    \scalebox{1}{
    \begin{tabular}{c|cccc}
        \hline
        \textbf{Stage} & $E_{\text{rec}}$ $\downarrow$ & \textbf{Sim} $\uparrow$ & \textbf{SAM} $\downarrow$ & \textbf{ERGAS} $\downarrow$ \\
        \hline
        S1 & 0.000 & 1.000 & 2.867 & 2.103 \\
        S2 & 0.087 & 0.943 & - & - \\
        S3 & 0.089 & 0.941 & 2.873 & 2.110 \\
        \hline
        $\Delta$ & +0.089 & -0.059 & +0.006 & +0.007 \\
        \hline
    \end{tabular}}
    \label{tab:guidance_consistency}
\end{table} 

\begin{table}[t]
    \caption{The ablation study on the proposed module and strategy with 20 WV3 reduced-resolution samples.}
    \centering\renewcommand{\arraystretch}{1.35}\footnotesize\setlength{\tabcolsep}{0.5pt}
    \scalebox{1}{
    \begin{tabular}{c|cccc}
        \hline
        Ablation & SAM(\ensuremath{\pm}std)\ensuremath{\downarrow} & ERGAS(\ensuremath{\pm}std)\ensuremath{\downarrow} & Q\(2^{n}\)(\ensuremath{\pm}std)\ensuremath{\uparrow} & SCC(\ensuremath{\pm}std)\ensuremath{\uparrow} \\ 
        \hline
        S1 (GT guidance) & 2.8670 & 2.1033 & 0.9260 & 0.9870 \\ 
        \hline
        Joint Training & 3.2743 & 2.3766 & 0.9141 & 0.9812 \\
        w/o S3 fine-tuning & 3.1673 & 2.3365 & 0.9156 & 0.9831\\
        \hline
        Standard Conv & 3.3252 & 2.4666 & 0.9044 & 0.9807 \\
        + Affine guidance & 2.9324 & 2.1622 & \textbf{0.9247} & 0.9856 \\
        + LAGConv & 2.9418 & 2.1758 & 0.9237 & 0.9856 \\
        + DiGAConv (Ours) & \textbf{2.8732} & \textbf{2.1098} & 0.9209 & \textbf{0.9868} \\
        \hline
    \end{tabular}}
    \label{abl}
\end{table}

\noindent\textbf{Results on Full-Resolution Examples.} We conducted comprehensive evaluations of our proposed method on the WV3, QB, and GF2 datasets at full resolution, with detailed quantitative results presented in Tab. \ref{wv3} and Tab. \ref{gf2}, while corresponding visual results for both WV3 and QB datasets are illustrated in Fig. \ref{wv3qbfullvisual}. Our method consistently demonstrates highly competitive performance across all evaluated datasets, effectively validating both its practical applicability and inherent robustness when deployed \mbox{in diverse real-world scenarios.}

\noindent\textbf{Results on Generalization Examples.} To validate the generalization capability of the proposed method, we evaluated the model trained on the WV3 dataset using reduced-resolution samples from the WV2 dataset. As illustrated in Tab. \ref{wv2}, our method achieved competitive results across key evaluation metrics, showing notable improvements in Q8 and SCC, thereby \mbox{demonstrating reasonable generalization ability.}

\begin{table}[h]

    \caption{Comparison of test results for different numbers of channels and kernel size on WV3 reduced samples.}
    \centering 
    \renewcommand{\arraystretch}{1.5}
    \footnotesize\setlength{\tabcolsep}{0.8pt}
    \scalebox{0.95}{
    \begin{tabular}{c|cccc}
        \hline
        C\&K & SAM(\ensuremath{\pm}std)\ensuremath{\downarrow} & ERGAS(\ensuremath{\pm}std)\ensuremath{\downarrow} & Q\(2^{n}\)(\ensuremath{\pm}std)\ensuremath{\uparrow} & SCC(\ensuremath{\pm}std)\ensuremath{\uparrow}\\
        \hline
        128 \& \( 3^2 \) & 2.9103\ensuremath{\pm}0.5993 & 2.1459\ensuremath{\pm}0.5242 & 0.9203\ensuremath{\pm}0.0887 & 0.9861\ensuremath{\pm}0.0050 \\
        32 \& \( 3^2 \) & 2.9404\ensuremath{\pm}0.5783 & 2.1677\ensuremath{\pm}0.5382 & 0.9193\ensuremath{\pm}0.0836 & 0.9856\ensuremath{\pm}0.0048 \\
        64 \& \( 7^2 \) & \underline{2.8826\ensuremath{\pm}0.5927} & \textbf{2.1073\ensuremath{\pm}0.5182} & \underline{0.9207\ensuremath{\pm}0.0888} & \underline{0.9866\ensuremath{\pm}0.0047} \\
        64 \& \( 3^2 \) (ours) & \textbf{2.8732\ensuremath{\pm}0.5923} & \underline{2.1098\ensuremath{\pm}0.5149} & \textbf{0.9209\ensuremath{\pm}0.0888} & \textbf{0.9868\ensuremath{\pm}0.0047}\\
        \hline
    \end{tabular}}
    
    \label{c&k}
\end{table}

{
\noindent\looseness=1\textbf{Computational Complexity.}
As demonstrated in Tab. \ref{wv2}, we conducted a comprehensive comparison of computational complexity between our proposed method and ten DL-based SOTA approaches. The comparative analysis reports the total model complexity; the compact DM controls, rather than eliminates, the additional computational overhead. This computational efficiency can be attributed to the minimalist architecture of our denoising network, which comprises merely two linear layers interconnected with $\mathrm{LeakyReLU}$. This lightweight configuration reduces overhead while generating high-quality guidance, striking an optimal balance \mbox{between performance and efficiency.}\par}

\begin{table}[t]
    \caption{Comparison of test results for guidance incorporating different types of information on WV3 reduced samples.}
    \centering\renewcommand{\arraystretch}{1.5}
    \footnotesize\setlength{\tabcolsep}{1.2pt}
    \scalebox{1}{
    \begin{tabular}{c|cccc}
        \hline
        Ablation & SAM(\ensuremath{\pm}std)\ensuremath{\downarrow} & ERGAS(\ensuremath{\pm}std)\ensuremath{\downarrow} & Q\(2^{n}\)(\ensuremath{\pm}std)\ensuremath{\uparrow} & SCC(\ensuremath{\pm}std)\ensuremath{\uparrow} \\ 
        \hline
        Spa & 3.0605\ensuremath{\pm}0.6429 & 2.3242\ensuremath{\pm}0.6029 & 0.9173\ensuremath{\pm}0.0886 & 0.9829\ensuremath{\pm}0.0059 \\
        Spec & 2.9125\ensuremath{\pm}0.6000 & 2.1489\ensuremath{\pm}0.5241 & 0.9203\ensuremath{\pm}0.0886 & 0.9861\ensuremath{\pm}0.0050 \\
        Spa+Spec & \textbf{2.8732\ensuremath{\pm}0.5923} & \textbf{2.1098\ensuremath{\pm}0.5149} & \textbf{0.9209\ensuremath{\pm}0.0888} & \textbf{0.9868\ensuremath{\pm}0.0047} \\
        \hline
    \end{tabular}}
    \label{spaspec}
\end{table}

\begin{table*}[!t]
\caption{Results on the CAVE and HARVARD datasets. (\textbf{Bold}: best; \underline{Underline}: second best)}
\centering\setlength{\tabcolsep}{4.3pt}
\renewcommand{\arraystretch}{1.64}
\begin{tabular}{c|cccc|cccc}
\hline
\hline
Method & \multicolumn{4}{c|}{CAVE} & \multicolumn{4}{c}{HARVARD} \\
\cline{2-9}  & PSNR(\ensuremath{\pm}std)\ensuremath{\uparrow} & SAM(\ensuremath{\pm}std)\ensuremath{\downarrow} & ERGAS(\ensuremath{\pm}std)\ensuremath{\downarrow} & SSIM(\ensuremath{\pm}std)\ensuremath{\uparrow} & PSNR(\ensuremath{\pm}std)\ensuremath{\uparrow} & SAM(\ensuremath{\pm}std)\ensuremath{\downarrow} & ERGAS(\ensuremath{\pm}std)\ensuremath{\downarrow} & SSIM(\ensuremath{\pm}std)\ensuremath{\uparrow} \\
\hline
MTF-GLP-HS \cite{selva2015hypersharpening} & 37.74\ensuremath{\pm}3.88 & 4.51\ensuremath{\pm}1.60 & 4.55\ensuremath{\pm}2.65 & 0.974\ensuremath{\pm}0.016 & 41.09\ensuremath{\pm}4.37 & 2.76\ensuremath{\pm}0.76 & 3.41\ensuremath{\pm}1.04 & 0.974\ensuremath{\pm}0.013 \\
LTTR \cite{LTTR} & 35.85\ensuremath{\pm}3.49 & 6.99\ensuremath{\pm}2.55 & 5.99\ensuremath{\pm}2.92 & 0.956\ensuremath{\pm}0.029 & 40.88\ensuremath{\pm}3.94 & 4.01\ensuremath{\pm}1.27 & 4.03\ensuremath{\pm}2.18 & 0.957\ensuremath{\pm}0.035 \\
LTMR \cite{LTMR} & 37.07\ensuremath{\pm}3.60 & 5.77\ensuremath{\pm}2.00 & 5.06\ensuremath{\pm}2.40 & 0.968\ensuremath{\pm}0.021 & 40.87\ensuremath{\pm}3.96 & 4.00\ensuremath{\pm}1.27 & 4.03\ensuremath{\pm}2.17 & 0.957\ensuremath{\pm}0.035 \\
ResTFNet \cite{ResTFNet} & 45.58\ensuremath{\pm}5.47 & 2.82\ensuremath{\pm}0.70 & 2.36\ensuremath{\pm}2.59 & 0.993\ensuremath{\pm}0.006 & 45.93\ensuremath{\pm}4.35 & 2.61\ensuremath{\pm}0.69 & 2.56\ensuremath{\pm}1.32 & 0.985\ensuremath{\pm}0.008 \\
SSRNet \cite{SSRNet} & 48.62\ensuremath{\pm}3.92 & 2.54\ensuremath{\pm}0.84 & 1.64\ensuremath{\pm}1.22 & \underline{0.995\ensuremath{\pm}0.002} & \underline{48.00\ensuremath{\pm}3.36} & 2.31\ensuremath{\pm}0.60 & 2.30\ensuremath{\pm}1.26 & 0.987\ensuremath{\pm}0.007 \\
MoG-DCN \cite{MoG-DCN} & \underline{51.69\ensuremath{\pm}4.09} & \textbf{1.97\ensuremath{\pm}0.61} & \textbf{1.10\ensuremath{\pm}0.81} & \textbf{0.997\ensuremath{\pm}0.002} & 47.96\ensuremath{\pm}4.10 & 2.11\ensuremath{\pm}0.52 & \textbf{1.91\ensuremath{\pm}0.83} & \underline{0.988\ensuremath{\pm}0.007} \\
Fusformer \cite{hu2022fusformer} & 49.98\ensuremath{\pm}8.10 & 2.20\ensuremath{\pm}0.85 & 2.53\ensuremath{\pm}5.31 & 0.994\ensuremath{\pm}0.011 & 47.87\ensuremath{\pm}5.13 & 2.84\ensuremath{\pm}2.07 & 2.04\ensuremath{\pm}0.99 & 0.986\ensuremath{\pm}0.010 \\
DBIN \cite{wang2019dbin} & 50.88\ensuremath{\pm}4.25 & 2.15\ensuremath{\pm}0.63 & 1.23\ensuremath{\pm}1.03 & \textbf{0.997\ensuremath{\pm}0.003} & 47.91\ensuremath{\pm}3.88 & 2.31\ensuremath{\pm}0.46 & 1.99\ensuremath{\pm}0.82 & \underline{0.988\ensuremath{\pm}0.007} \\
DHIF \cite{DHIF} & 51.07\ensuremath{\pm}4.16 & \underline{2.01\ensuremath{\pm}0.63} & 1.22\ensuremath{\pm}0.97 & \textbf{0.997\ensuremath{\pm}0.002} & 47.68\ensuremath{\pm}3.85 & 2.32\ensuremath{\pm}0.53 & \underline{1.95\ensuremath{\pm}0.92} & \underline{0.988\ensuremath{\pm}0.007} \\
3DTNet \cite{3DTNet} & 51.38\ensuremath{\pm}4.18 & 2.16\ensuremath{\pm}0.70 & 1.15\ensuremath{\pm}1.01 & \textbf{0.997\ensuremath{\pm}0.003} & 47.78\ensuremath{\pm}4.42 & \textbf{2.04\ensuremath{\pm}0.53} & 2.02\ensuremath{\pm}0.93 & \textbf{0.989\ensuremath{\pm}0.006} \\
DiGAConv (ours) & \textbf{51.70\ensuremath{\pm}4.20} & 2.15\ensuremath{\pm}0.74 & \underline{1.13\ensuremath{\pm}0.99} & \textbf{0.997\ensuremath{\pm}0.002} & \textbf{48.10\ensuremath{\pm}3.53} & \underline{2.09\ensuremath{\pm}0.51} & 1.97\ensuremath{\pm}0.94 & \textbf{0.989\ensuremath{\pm}0.005} \\
\hline
\hline
\end{tabular}
\label{caveharvard}
\end{table*}

\subsection{Distribution Consistency Analysis}

{We quantitatively evaluate the consistency between training and inference guidance distributions to validate our three-stage training strategy by employing three complementary metrics: Reconstruction Error, Cosine Similarity, and Performance Gap. The Reconstruction Error $E_{\text{rec}}$ measures the average difference between the ground truth ($\mathbf{G}_{\text{GT}}$) and the estimated distributions ($\hat{\mathbf{G}}$), defined as $E_{\text{rec}} = \frac{1}{N}\sum_{i=1}^{N}\|\mathbf{G}_{\text{GT}}^{(i)} - \hat{\mathbf{G}}^{(i)}\|_2$. The Cosine Similarity $\text{Sim}$ assesses the directional similarity between these distributions, calculated as $\text{Sim} = \frac{1}{N}\sum_{i=1}^{N}\frac{\mathbf{G}_{\text{GT}}^{(i)} \cdot \hat{\mathbf{G}}^{(i)}}{\|\mathbf{G}_{\text{GT}}^{(i)}\|_2 \|\hat{\mathbf{G}}^{(i)}\|_2}$. Lastly, the Performance Gap $\Delta_{\text{SAM}}$ indicates the difference in performance between the initial and final stages of the training process. As shown in Tab. \ref{tab:guidance_consistency}, the diffusion model achieves low reconstruction error and high similarity, indicating successful approximation of the GT guidance distribution. The minimal performance degradation from S1 to S3 demonstrates that the generated guidance retains sufficient quality for pansharpening. Tab. \ref{abl} further validates our design through training strategy ablation: joint training yields inferior results due to unstable guidance generation, while omitting S3 incurs performance penalty from distribution mismatch, confirming the necessity \mbox{of our three-stage approach.}

}
\subsection{Ablation Study}
\begin{figure}
    \centering
    \includegraphics[width=1\linewidth]{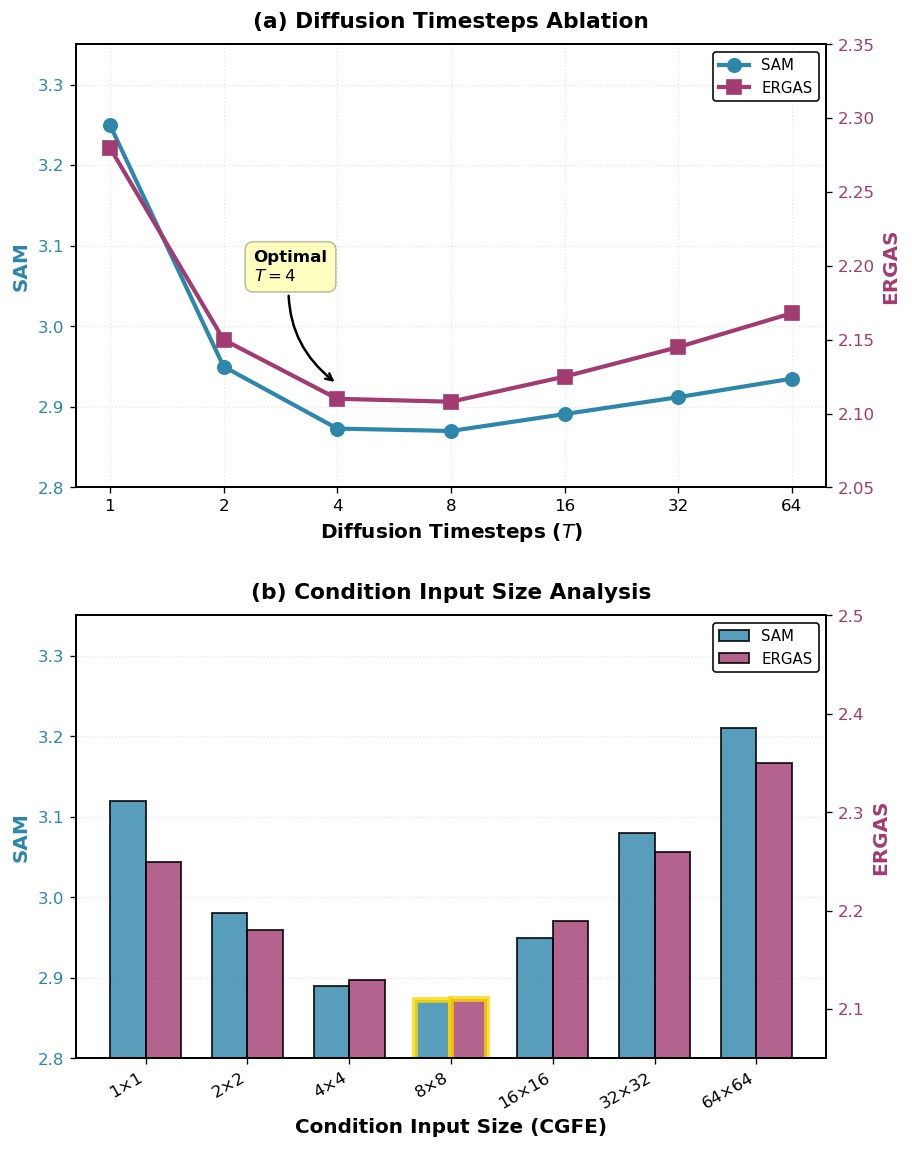}
    \caption{Ablation studies on diffusion model design. (a) Diffusion timesteps. (b) Condition input size.}
    \label{channel}
\end{figure}

\noindent\textbf{Validation of the Proposed Module and Strategy.} To validate the contributions of the proposed modules and strategies, we conducted comprehensive ablation studies on WV3 reduced-resolution samples. As shown in Tab. \ref{abl}, the experiments include four versions: \textit{V1)} Single-stage training with standard convolutions; \textit{V2)} Our three-stage training strategy integrating guidance via affine transformations; \textit{V3)} Extending \textit{V2} by replacing standard convolutions with LAGConv; and \textit{V4)} Replacing LAGConv with DiGAConv and removing affine transformations, representing our final method. The full model improves SAM, ERGAS, and SCC over the listed variants using generated guidance, while affine guidance achieves a higher quality index. S1 results with GT guidance \mbox{are included for reference.}

\noindent\textbf{The Spatial and Spectral Information in Guidance.} We evaluated test results across three configurations: guidance containing only spatial information, only spectral information, or both. The experimental results in Tab. \ref{spaspec} demonstrate that the model reaches optimal performance only when both spatial and spectral information are simultaneously available, underscoring the importance of their joint contribution \mbox{to guiding DiGAConv effectively.}

\begin{figure*}[!t]
    \centering
    \includegraphics[width=1\linewidth]{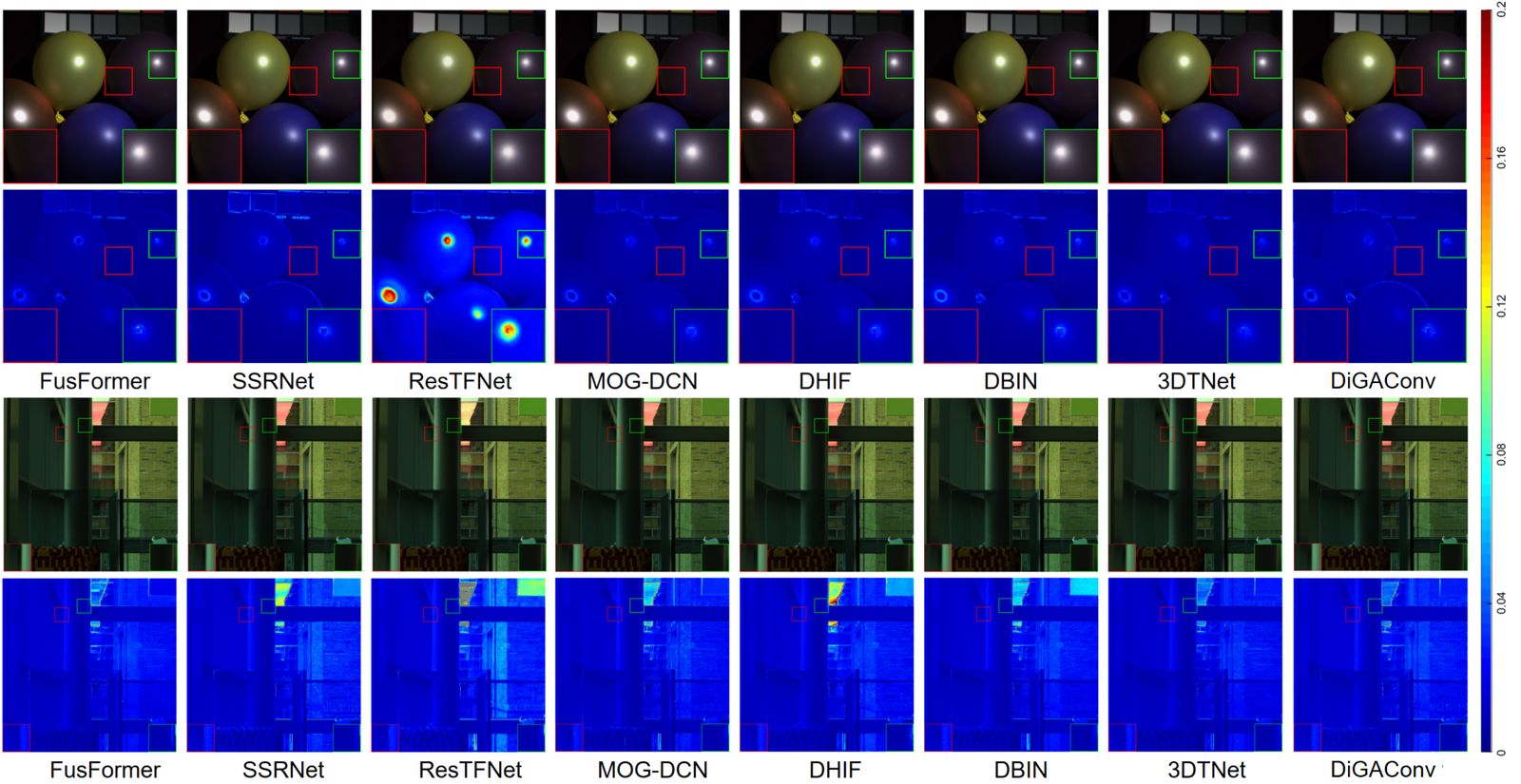}
    \caption{Qualitative comparison on the CAVE and HARVARD datasets. The first and third rows show RGB outputs, while the second and fourth rows display residuals relative to ground truth.}
    \label{caveharvardfig}
\end{figure*}

\noindent\textbf{The Influence of the Condition in S2.} The guidance fitting by DM in Stage 2 plays a critical role in the overall training process. We observe that the effectiveness of DM's guidance fitting varies with the size of the condition extracted by CGFE. Fig. \ref{channel}(b) shows the lowest plotted SAM and ERGAS at $8 \times 8$, with higher errors for smaller and \mbox{larger condition-input spatial sizes.}

\noindent\textbf{Comparisons of Channels and Kernel Size.} As shown in Tab. \ref{c&k}, we conducted comprehensive experiments with multiple configurations. Our chosen configuration (64\( \times \)3\( \times \)3) achieves the best balance between performance and efficiency. While 64\( \times \)7\( \times \)7 configuration shows marginally superior ERGAS scores, our chosen configuration effectively optimizes computational resource utilization while consistently maintaining SOTA results across most evaluation metrics, especially in spectral fidelity preservation, which remains fundamentally critical \mbox{for high-quality pansharpening applications.}

\noindent\textbf{Effect of Diffusion Timesteps.} We systematically evaluate the impact of the number of diffusion timesteps $T$ on pansharpening performance. Unlike standard generative diffusion models that typically require $T \approx 1000$ to traverse from pure noise to structured data, our diffusion model serves a fundamentally different purpose: refining feature representations rather than generating from scratch. Fig. \ref{channel}(a) presents the ablation study across $T \in \{1, 2, 4, 8, 16, 32, 64\}$ on the WV3 dataset. We use $T=4$ to balance reconstruction quality and the \mbox{number of denoising steps.} 

\balance
\vspace{-6.5pt}
\subsection{Extension to Another Application}

To evaluate the robustness and adaptability of our proposed model across different domains, we extend its application to hyperspectral image super-resolution (HISR). This task involves fusing a low-resolution hyperspectral image (LR-HSI) with a high-resolution multispectral image (HR-MSI) to generate a high-resolution hyperspectral image (HR-HSI). Following the evaluation framework established by \cite{xie2022mhfnet}, we conduct quantitative comparisons against ten methods:  MTF-GLP-HS \cite{selva2015hypersharpening}, LTTR \cite{LTTR}, LTMR \cite{LTMR}, SSRNet \cite{SSRNet}, ResTFNet \cite{ResTFNet}, Fusformer \cite{hu2022fusformer}, MoG-DCN \cite{MoG-DCN}, DBIN \cite{wang2019dbin}, DHIF \cite{DHIF}, and 3DTNet \cite{3DTNet}. Tab. \ref{caveharvard} presents the quantitative results on two widely adopted benchmark datasets, CAVE \cite{CAVE} and Harvard \cite{HARVARD}. The experimental results reveal that our method achieves consistently competitive performance across all standard evaluation metrics, thereby confirming its robust effectiveness in this challenging multi-modal fusion task. Visual comparisons with other methods are presented in Fig. \ref{caveharvardfig}, where our method produces visually superior results with enhanced spatial detail preservation and \mbox{reduced spectral distortion artifacts.}

\section{Conclusion}
In this paper, we propose DiGAConv, a novel pansharpening approach to address the redundancy issue in standard convolutional kernels. By utilizing GT-derived guidance generated through a DM, DiGAConv enhances the adaptability and efficiency of convolution operations. To enable the DM to generate high-quality guidance, we introduce a three-stage training strategy that effectively guides their extraction and fitting. Extensive experiments demonstrate our method's competitive performance across various scenarios, including reduced and full-resolution settings.  This work provides a new perspective for integrating guidance knowledge into adaptive convolution frameworks, advancing the field \mbox{of image fusion tasks.}

\vspace{-6.5pt}
\section{Limitations and Future Work}

While DiGAConv achieves competitive performance, several limitations remain. Firstly, the DM used in DiGAConv requires GT images during the pretraining stages S1-S2, which restricts its applicability in domains where paired data are scarce. Although the learned model can generalize across scenes, this dependence on ground-truth data is a notable constraint. Secondly, there is a computational overhead associated with the DM. Despite the model using only \(T=4\) steps, which is significantly faster than standard diffusion, it still adds a small amount of overhead per image compared to direct convolution. Future work could explore knowledge distillation to a feedforward network to address this issue. Lastly, Theorem \ref{thm:rank_enhancement} gives sufficient conditions for numerical-rank enhancement under broadcast guidance. These conditions are not imposed during training and do not guarantee enhancement for every learned mask or improved generalization. \mbox{The benefit remains task-dependent.}

\pagebreak[4]
\nobalance
\bibliographystyle{IEEEtran} 
\bibliography{reference}

\end{document}